\pdfoutput=1
\documentclass[11pt,onecolumn]{cleantechnicalreport}
\usepackage[authoryear,round,sort]{natbib}
\usepackage{hybridfrontmatter}
\usepackage{array,ragged2e,mathtools}
\usetikzlibrary{arrows.meta,calc,positioning,backgrounds}
\definecolor{DeepTeal}{HTML}{00685E}
\definecolor{Sky}{HTML}{256099}
\definecolor{Plum}{HTML}{684992}
\definecolor{Rust}{HTML}{AD4532}
\definecolor{Amber}{HTML}{925216}
\definecolor{Muted}{HTML}{465D73}
\definecolor{Fine}{HTML}{B8C9D9}
\definecolor{Wash}{HTML}{F0F5FA}
\definecolor{Mint}{HTML}{E7F5F1}
\definecolor{Lilac}{HTML}{F2EEF9}
\definecolor{Sand}{HTML}{FFF2DF}
\definecolor{Rose}{HTML}{FDEDE7}
\setlist[itemize]{leftmargin=1.4em,topsep=2pt,itemsep=2pt,parsep=0pt,partopsep=0pt}
\newcommand{\lead}[1]{\par\noindent\textbf{#1.}\enspace\ignorespaces}

\newcommand{\code}[1]{{\small\texttt{#1}}}
\newcommand{\na}{\textcolor{Muted}{\textemdash}}
\newcolumntype{Y}{>{\RaggedRight\arraybackslash}X}
\newcolumntype{L}[1]{>{\RaggedRight\arraybackslash}p{#1}}
\newcommand{\thd}[1]{\leavevmode{\bfseries\color{ReportTheme}#1}}
\newcommand{\tablefont}{\fontsize{9.4}{11.5}\selectfont\renewcommand{\arraystretch}{1.18}\setlength{\tabcolsep}{4pt}}

\newcommand{\figfont}[1]{\normalfont\fontfamily{phv}\fontsize{#1}{#1}\selectfont}
\newcommand{\figbold}[1]{\figfont{#1}\bfseries}
\newcommand{\safefig}[1]{\resizebox{\linewidth}{!}{#1}}

\tikzset{arr/.style={-{Stealth[length=1.9mm,width=1.5mm]},line width=.72pt,draw=Muted},guide/.style={line width=.5pt,draw=Fine},panel/.style={rounded corners=1.5mm,draw=Fine,fill=Wash,line width=.5pt}}
\newcommand{\taskfont}{\fontsize{9.4}{11.3}\selectfont\renewcommand{\arraystretch}{1.22}\setlength{\tabcolsep}{3.5pt}}

\newcommand{\resultfont}[1]{\fontsize{8.7}{10.1}\selectfont\renewcommand{\arraystretch}{#1}\setlength{\tabcolsep}{3pt}}

\newcommand{\ReportName}{RoboRSIBench: Benchmarking Recursive Self-Improvement in
Embodied Agents}
\title{RoboRSIBench: Benchmarking Recursive Self-Improvement in
Embodied Agents}
\DeclareRobustCommand{\RoboRSIAuthorBlock}{%
  \parbox{\linewidth}{%
    \centering
    {\normalfont\fontsize{11}{15}\selectfont
      \mbox{\textbf{Weiye~Hu}\textsuperscript{1\textcolor{ReportTheme}{*\S}}}, \mbox{\textbf{Baijun~Chen}\textsuperscript{1,6\textcolor{ReportTheme}{*\S}}}, \mbox{\textbf{Zhangzheng~Tu}\textsuperscript{1,6\textcolor{ReportTheme}{*}}}, \mbox{\textbf{Chen~Jing}\textsuperscript{2}}, \mbox{\textbf{Zeming~Yang}\textsuperscript{1}},
      \mbox{\textbf{Zihuan~Peng}\textsuperscript{1}}, \par
      \mbox{\textbf{Zanxin~Chen}\textsuperscript{1}}, \mbox{\textbf{Yuhao~Wang}\textsuperscript{3}}, \mbox{\textbf{Shengfang~Zhai}\textsuperscript{3}}, \mbox{\textbf{Zihan~Yang}\textsuperscript{4}}, \mbox{\textbf{Jiaheng~Zhang}\textsuperscript{3}}, \mbox{\textbf{Mingyu~Ding}\textsuperscript{5}},       \mbox{\textbf{Weinan~Zhang}\textsuperscript{1,6}}, \mbox{\textbf{Xiaokang~Yang}\textsuperscript{1}}, \mbox{\textbf{Yao~Mu}\textsuperscript{1,6\textcolor{ReportTheme}{\dag}}}\par
    }%
    \vspace{0.5em}
    {\normalfont\fontsize{9}{12}\selectfont
      \mbox{\textsuperscript{1}Shanghai Jiao Tong University} \quad \mbox{\textsuperscript{2}Zhejiang University}\quad
      \mbox{\textsuperscript{3}National University of Singapore} \par \mbox{\textsuperscript{4}Shenzhen University}\quad
      \mbox{\textsuperscript{5}University of North Carolina at Chapel Hill}
      \mbox{\textsuperscript{6}Shanghai AI Laboratory}\par
      \vspace{0.4em}
      \textcolor{ReportTheme}{*}\,Co-first authors\qquad \textcolor{ReportTheme}{\S}\,Co-project leaders\qquad \textcolor{ReportTheme}{\dag}\,Corresponding author\par
    }%
  }%
}
\author{\RoboRSIAuthorBlock}
\reportauthornote{RoboRSIBench \enspace\textbar\enspace Technical report \enspace\textbar\enspace December 2026}
\hypersetup{pdftitle={\ReportName},pdfauthor={Weiye Hu, Baijun Chen, Zhangzheng Tu, Chen Jing, Zeming Yang, Zihuan Peng, Zanxin Chen, Yuhao Wang, Shengfang Zhai, Zihan Yang, Jiaheng Zhang，Mingyu Ding, Xiaokang Yang},pdfsubject={Embodied agent evaluation},linkcolor=ReportTheme,citecolor=DeepTeal,urlcolor=ReportTheme}
\begin{abstract}
Foundation models enable embodied agents to improve through physical interaction by iteratively refining their own code, skills, or memory---a capability known as \emph{recursive self-improvement} (RSI). However, rising success rates on a repeatedly practiced task can reflect narrow trajectory memorization rather than generalizable competence. To separate transferable capability growth from single-task overfitting, we introduce \textbf{RoboRSIBench}, a benchmark and evaluation framework for embodied RSI. Built on continuous simulation environments, RoboRSIBench comprises 30 dynamic, time-critical, and mobile manipulation tasks across kitchen, biological laboratory, and supermarket domains, organized into a three-tier skill-dependency directed acyclic graph (DAG) with fine-grained physical verification. Under a two-stage \emph{Playground--Exam} protocol, agents allocate a 6,000-control-step practice budget with graded reset feedback, freeze updated experience as versioned snapshots, and undergo isolated single-attempt evaluation. By contrasting \emph{Zero-Shot}, \emph{Direct Practice}, and \emph{DAG Transfer} across two representative RSI agents---EmbodiedEvo and RPent---RoboRSIBench reveals when autonomous practice produces reusable skills versus brittle specialization. Project page: \url{https://scalelab-evolve.github.io/roborsibench.github.io}.
\end{abstract}
\begin{document}
\maketitle
\suppressfloats[t]
\begin{figure}[!t]
\centering
\includegraphics[width=\linewidth]{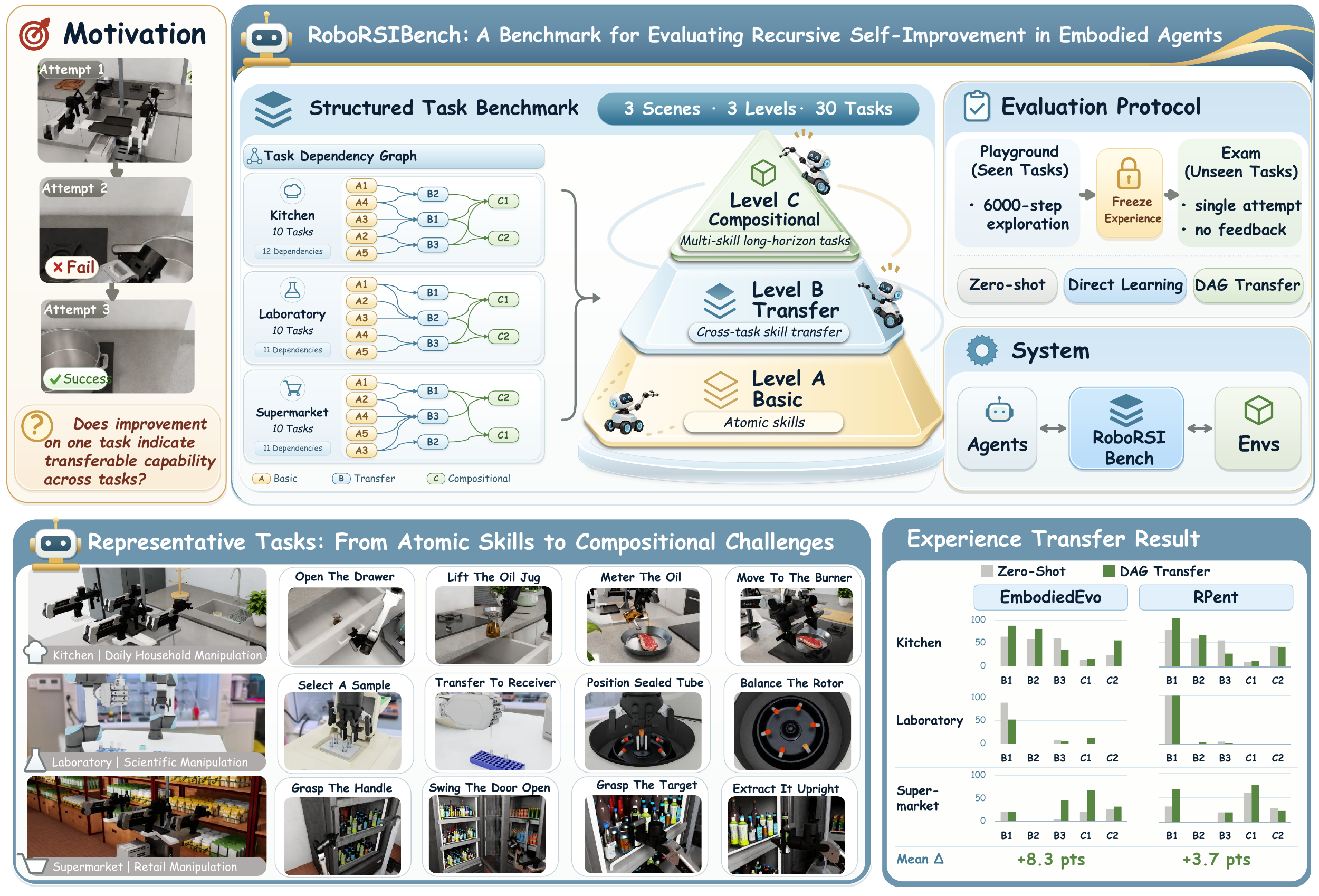}
\caption{\textbf{Overview of RoboRSIBench.}
Motivated by whether single-task gains translate into transferable competence (left), RoboRSIBench organizes 30 tasks across three domains into a three-tier skill-dependency DAG spanning foundational (Level~A), extended (Level~B), and compositional (Level~C) challenges (center). Under the \emph{Playground--Exam} protocol (top right), agents practice within a 6,000-step budget, freeze experience snapshots, and undergo isolated single-attempt evaluation across Zero-Shot, Direct Practice, and DAG Transfer regimes, revealing how practice gains transfer to downstream tasks (bottom right).}
\label{fig:overview}
\end{figure}
\section{Introduction}
\label{sec:intro}

An embodied agent can revise its retrieval code after a failed grasp and try again. After several rounds of practice, it may reliably retrieve a requested bottle from an open chiller. How much does that experience help when another bottle blocks access to the target? This question arises whenever an agent can use the outcome of one interaction to change how it approaches the next. Foundation models make this possible by interpreting observations and revising executable plans~\citep{Liang2022CodeAP,Fu2026CaPXAF,Zhang2026AnUR}. We study this form of recursive self-improvement (RSI) in agents that update their code, skills, or memory while their model weights remain fixed.

The same gain in retrieval success can have two quite different explanations. An agent might remember where to reach on a familiar shelf, or it might learn to adjust its grasp to a bottle's observed pose. Repeated trials on that shelf reward either strategy. We call the inference that such a gain alone establishes a transferable skill the illusion of self-improvement. Existing evaluations address parts of this problem. CALVIN tests whether a policy can execute a sequence of instructions~\citep{mees2022calvinbenchmarklanguageconditionedpolicy}, and RoboTwin~2.0 tests bimanual manipulation under changes in scene conditions~\citep{Chen2025RoboTwin2A}. LIBERO examines transfer across a sequence of learning tasks~\citep{Liu2023LIBEROBK}. EmbodiedCLBench tests whether agents can combine skills learned on basic tasks to solve unseen tasks in a discrete-action setting~\citep{Huang2026EmbodiedCLBenchEC}. We ask how performance on a fixed manipulation task in continuous simulation changes when an agent practices the target itself, practices only its prerequisites, or attempts it without prior practice.
To make that comparison possible, we introduce RoboRSIBench, a suite of 30 manipulation tasks across kitchen, biological laboratory, and supermarket environments. Within each domain, a three-tier directed acyclic graph (DAG) links foundational skills to tasks that combine them under new physical constraints. For example, clearing access to a bottle and grasping it can be practiced separately before the agent encounters an obstructed retrieval. Physics continues to advance while the agent reasons, so a delayed decision can affect a moving object or a timed process. An independent verifier tracks physical state, event order, and timing. At the end of a practice attempt, its 0--100 progress score distinguishes failures at different stages, giving the agent evidence for its next revision even when it has yet to complete the task.

The graph determines which experience an agent can bring into the \emph{Exam}. In the \emph{Playground}, the agent has up to 6,000 control steps per practiced task. We then freeze its accumulated experience and give it one attempt per held-out seed, with no verifier feedback. In the chiller example, the agent faces the same obstructed retrieval whether it arrives without practice (\emph{Zero-Shot}), after practicing that retrieval (\emph{Direct Practice}), or after practicing only its prerequisites (\emph{DAG Transfer}).

Our main contributions are fourfold:
\begin{itemize}
  \item \textbf{A continuous, multi-domain embodied RSI benchmark.} We introduce 30 manipulation tasks across kitchen, biological laboratory, and supermarket environments. A three-tier skill-dependency graph in each domain links prerequisite tasks to downstream tasks that combine their skills.
  \item \textbf{Fine-grained physical verification.} A host-side verifier tracks physical state, event order, and timing to score progress from 0 to 100 alongside binary task success.
  \item \textbf{An isolated Playground--Exam protocol.} We run each agent in an OS sandbox, freeze its practice experience as a versioned snapshot, and evaluate that snapshot in a single attempt per held-out seed with no verifier feedback.
  \item \textbf{Empirical findings on embodied RSI.} Peak practice scores can mask overfitting, prerequisite practice raises mean task completion by 5.3 percentage points for each agent despite regressions on some targets, and both agents achieve these gains by revising code or memory within fixed learning workflows.
\end{itemize}

\section{Related Work}
\label{sec:related}

\subsection{Recursive Self-Improvement in AI}
Recursive self-improvement (RSI) spans overlapping ways of updating an AI system across trials~\citep{202609.2680}.
Some methods keep model weights fixed and accumulate non-parametric experience by refining prompts, memory, or workflows from past interactions and feedback~\citep{Shinn2023ReflexionLA,Zhao2023ExpeLLA,Wang2024AgentWM,Zhang2025AgenticCE}.
Others edit the executable system directly, generating new agent programs and modules~\citep{Hu2024AutomatedDO}, revising harnesses from execution traces~\citep{Lee2026MetaHarnessEO,Lin2026AgenticHE,Zhang2026SelfHarnessHT,Shao2026HarnessR1LT}, or evolving codebases over time, as in the Darwin G\"odel Machine~\citep{Zhang2025DarwinGM} and self-modifying research agents~\citep{Srikanth2026RecursiveSO}.
Recent work also targets the improvement loop itself: making the meta-agent editable alongside task code~\citep{Zhang2026Hyperagents}, replaying exploration trees to refine search with a fixed base agent~\citep{Zheng2026DreamRSIRS}, or coordinating updates across data, harnesses, and weights~\citep{Tan2026MetaRSIR}.
Whether iterative gains carry over to held-out tasks remains a central concern, motivating modular updates and regularized selection~\citep{Wu2026ModularRSIMA,Xia2026RRSIRR}.

\subsection{Self-Improving Embodied Agents}
Building on foundation-model code control and feedback-driven replanning~\citep{Liang2022CodeAP,Huang2022InnerME,Fu2026CaPXAF,Yang2026RoboMATCHMT}, self-improving embodied agents differ widely in what they update across trials.
While some retrain policy weights on self-generated rollouts~\citep{Bousmalis2023RoboCatAS}, many recent systems keep base models frozen and accumulate persistent experience instead: building skill libraries through interaction~\citep{Wang2023VoyagerAO,Tziafas2024LifelongRL,Lu2026ASPIREA,Zhang2026PlayfulAR}, carrying revised code and lessons across sessions in EmbodiedEvo~\citep{Li2026EmbodiedEvoSC}, guiding a frozen action model with memory in RPent~\citep{Zhang2026HarnessVS}, or updating prompts, symbolic skills, and orchestration software~\citep{Wang2026ReconstructPG,Zhang2026R2SIRR}.
Because progress on isolated skills does not guarantee reliable end-to-end execution~\citep{Wang2026WhatSR}, cross-task evaluation under controlled budgets, while preserving each agent's native update loop, is important for judging whether acquired experience forms reusable competence.

\par\medskip
\noindent\begin{minipage}{\linewidth}
\captionof{table}{\textbf{Evaluation protocols for embodied manipulation.} The clock column describes how simulation time advances while the agent chooses its next action.}\label{tab:recent-benchmarks}
\tablefont\fontsize{8.2}{9.2}\selectfont
\setlength{\tabcolsep}{2.3pt}\renewcommand{\arraystretch}{1.05}
\begin{tabularx}{\linewidth}{@{}L{.141\linewidth}L{.127\linewidth}L{.124\linewidth}L{.151\linewidth}L{.109\linewidth}L{.124\linewidth}Y@{}}
\toprule
\thd{Benchmark} & \thd{Simulation clock} & \thd{Task coverage} & \thd{Transfer or generalization} & \thd{Scoring} & \thd{Execution setup} & \thd{Test feedback and retries} \\
\midrule
\href{https://github.com/Lifelong-Robot-Learning/LIBERO}{LIBERO} & Step-driven & Tabletop & Lifelong task sequences & Task success & --- & Ends on success \\
\href{https://github.com/mees/calvin}{CALVIN} & Step-driven & Tabletop & Seen or held-out scenes & Mean chain length (of 5) & --- & Next instruction on success \\
\href{https://robotwin-platform.github.io/doc/usage/xpolicylab.html}{RoboTwin 2.0} & Step-driven & Bimanual tabletop & Clean and randomized scenes & Task success & Policy server & --- \\
\href{https://arxiv.org/abs/2607.04434}{RoboDojo} & Step-driven (sim) & Bimanual, sim and real & Held-out tasks (Open split) & Success and subtask credit & Policy server & Double-blind video grading (real) \\
\href{https://arxiv.org/abs/2603.22435}{CaP-Bench (CaP-X)} & Suite-specific & Single-arm, bimanual, mobile & Zero-shot tasks & Task success & Python sandbox & Pass@1, no reset. Multi-turn feedback \\
\href{https://arxiv.org/abs/2610.13021}{Embodied\allowbreak CLBench} & Offline state graph & Household tasks & Basic tasks to unseen compositions & Task success & Discrete action choices & New view per step, stops at goal or limit \\
\href{https://arxiv.org/abs/2611.12177}{Embodied First Exam} & Paused in Standard, live in Realtime & Dynamic, mobile, whole-body & --- & Task pass/fail & Separate containers & Hidden grader, reset rules by mode \\
\href{https://arxiv.org/abs/2611.31115}{RUIBench} & Fixed 8\,s of sim time per reply & Dynamic, time-critical & Held-out missions & Task success & Program sandbox & Verdict withheld \\
\href{https://ruabench.github.io/docs/evaluation-protocol.html}{RUABench} & 3 live modes, 1 paused & Dynamic, time-critical & Held-out compositions & 0--100 milestones & Policy adapter & --- \\
\midrule
\rowcolor{Mint}\textbf{RoboRSIBench} & Runs during inference & Dynamic, timed, mobile & Three-tier practice DAG & 0--100 physical progress & OS sandbox & One blind attempt per seed \\
\bottomrule
\end{tabularx}
\par\smallskip\noindent{\footnotesize\textit{Note.} A dash means the cited protocol leaves the feature unspecified. Embodied First Exam allows zero resets by default in Standard and Realtime. RoboRSIBench returns scores after practice attempts and freezes experience for the exam. The exam provides observations and action receipts with no verifier feedback.\par}
\end{minipage}\par
\medskip

\subsection{Evaluating Embodied Agents and Self-Improvement}
Traditional manipulation benchmarks evaluate policy-level performance across multitask, long-horizon, household, bimanual, and generalist settings~\citep{James2019RLBenchTR,Yu2019MetaWorldAB,mees2022calvinbenchmarklanguageconditionedpolicy,Li2022BEHAVIOR1KAB,Nasiriany2024RoboCasaLS,Mu_2025_CVPR,Chen2025RoboTwin2A,Chen2026RoboDojoAU,Mu2025RoboTwinDR}, while continual and compositional suites examine skill retention and transfer~\citep{Woczyk2021ContinualWA,MendezMendez2022CompoSuiteAC,Liu2023LIBEROBK,Wu2026ATOMBenchAR}.
Newer benchmarks evaluate complete interactive agents across code control, interfaces, and simulation timing~\citep{Fu2026CaPXAF,Wang2026EmbodiedFE,Chen2026RUIBenchWM,ruabench2026}, yet focus on characterizing execution capabilities rather than systematically varying prior practice history.

Studies of harness evolution report unstable gains and partial transfer~\citep{Wu2026HarnessDevCL}, underscoring the need for held-out test sets and budget-matched baselines~\citep{Wang2026RethinkingTE}.
To probe generalization directly, SelfImprove-Bench uses progressive levels to separate capability growth from scenario fitting~\citep{Xu2026SelfImproveBenchEG}, while Flex-RSI evaluates joint solution and harness optimization on hidden splits under fixed budgets~\citep{Zhang2026FlexRSIBR}.
In robotics, RobotAgentBench examines open-world autonomy alongside self-improvement experiments~\citep{Mao2026RobotAgentBenchTO}, and Robot Daily Exam studies cross-day learning through persistent experience and human--robot interaction~\citep{Deng2026RobotDE}.
Closest to our setup, EmbodiedCLBench also separates learning and testing to measure compositional transfer, but relies on offline state-transition graphs with pre-rendered views and discrete actions rather than online physical control~\citep{Huang2026EmbodiedCLBenchEC}.
RoboRSIBench brings controlled practice histories into continuous physical simulation: organizing tasks in a skill-dependency DAG, it evaluates frozen snapshots under Zero-Shot, Direct Practice, and DAG Transfer on matched held-out instances to separate direct-practice gains from experience transfer to unpracticed tasks.
Table~\ref{tab:recent-benchmarks} compares RoboRSIBench with prior benchmarks across physical interaction, task structure, scoring, isolation, and evaluation protocols.

\section{RoboRSIBench}
\label{sec:benchmark}

RoboRSIBench is a simulation benchmark designed to test whether practice on one set of physical tasks helps an embodied agent solve harder, unseen tasks. It brings together 30 manipulation tasks in NVIDIA Isaac Sim \citep{NVIDIA_Isaac_Sim}, a task graph specifying valid skill-transfer paths, and host-side verifiers that score intermediate progress alongside final completion. In this section, we walk through the domains and robot setups (Section~\ref{sec:overview}), core physical properties of the simulator (Section~\ref{sec:characteristics}), the task hierarchy and dependency graph (Section~\ref{sec:dag}), the 30-task suite (Section~\ref{sec:tasks}), and the scoring mechanism (Section~\ref{sec:scoring}).


\begin{figure}[tbp]
    \centering
    \includegraphics[width=\linewidth]{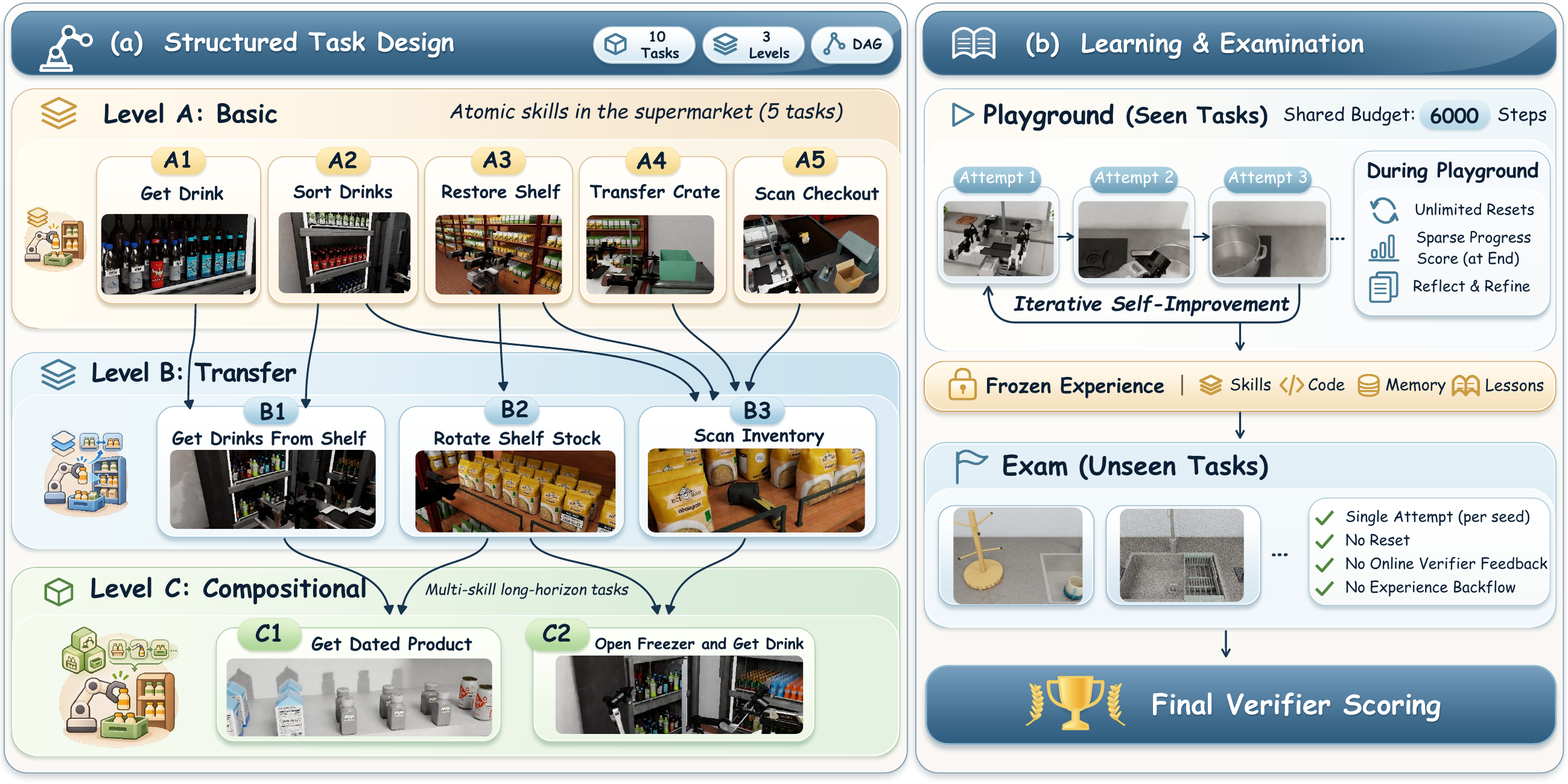}
    \caption{\textbf{Task hierarchy and evaluation protocol.}
    \textbf{(a)} The Supermarket task graph links ten tasks across three levels.
    \textbf{(b)} Agents revise their experience across Playground attempts
    within a shared control budget. The Exam tests a frozen snapshot in
    a single attempt per seed, with no online verifier feedback.}
    \label{fig:benchmark-design}
\end{figure}

\subsection{Benchmark Overview}
\label{sec:overview}

RoboRSIBench spans three domains---\emph{Kitchen}, \emph{Biological Laboratory}, and \emph{Supermarket}---with ten tasks each (Table~\ref{tab:domains}). Each domain contains five Foundational tasks (Level~A), three Extended tasks (Level~B), and two Compositional tasks (Level~C), arranged as a directed acyclic graph (DAG).

All tasks share a unified observation and control interface. Agents receive multi-view RGB or RGB-D streams (depending on the agent's requirements), proprioceptive joint and base states, and task-specific sensor outputs such as barcode scanner feeds. On the action side, agents output joint-space targets, end-effector pose and gripper commands where supported, or body-frame velocity commands for mobile bases, addressing individual arms by name in multi-robot scenes.

Most tasks randomize instance details across seeds---such as initial object poses, liquid volumes, or target tube orderings---while keeping the task rules and verifier fixed. Even when the scene layout stays constant, goals allow physical flexibility: in Supermarket~A4, for instance, the source and destination counters are fixed, and the crate can be placed anywhere on the target surface as long as it rests stably. Section~\ref{sec:framework} details the practice budgets and evaluation protocol built atop these environments.

\noindent\begin{minipage}{\linewidth}
\captionof{table}{\textbf{Domains, embodiments, and workspaces in RoboRSIBench.} Each domain contains ten tasks (five Level~A, three Level~B, and two Level~C). Sensing entries summarize observations exposed under default task profiles.}
\label{tab:domains}
\tablefont
\begin{tabularx}{\linewidth}{@{}L{34mm}L{54mm}Y@{}}
\toprule
\thd{Domain} & \thd{Embodiment and sensing} & \thd{Workspace and interactive assets} \\
\midrule
Kitchen & Mobile dual-arm ALOHA AgileX with head, bilateral wrist, and auxiliary body RGB-D/RGB views. & Counters, cutting boards, drawers, cooktop, sink, and mug rack, populated with cookware, utensils, ingredients, and liquids.\\[3pt]
Biological Laboratory & Single- and multi-arm fixed-base UR5e setups equipped with parallel grippers or a pipette-bearing dexterous hand, with multiple RGB views. & Workbenches, labeled tubes, caps, racks, thermal cycler, thermal mixer, and centrifuge, featuring interactive lids, locks, controls, and displays.\\[3pt]
Supermarket & Fixed-base and mobile dual-arm ALOHA AgileX with head, wrist, and fixed RGB-D/RGB views, plus handheld scanner feeds where applicable. & Aisles, multi-tier shelves, hinged freezer doors, checkout counters, labeled and dated goods, handheld barcode scanner, and crate.\\
\bottomrule
\end{tabularx}
\end{minipage}\par

\subsection{Benchmark Characteristics}
\label{sec:characteristics}

Four properties of RoboRSIBench distinguish it from static tabletop suites and directly affect how agents plan and revise their actions.

\lead{Simulation during deliberation}
The simulator continues stepping physics, liquid flow, and device timers while the agent thinks or queries observations (Figure~\ref{fig:timing}), without counting idle simulation steps against the action budget. Because objects can settle, liquids keep pouring, or timers expire between sensing and execution, the world state often changes by the time an action runs. Agents therefore need to refresh observations or use post-action frames to adjust on the fly.

\begin{minipage}{\linewidth}
\safefig{\begin{tikzpicture}[x=1mm,y=1mm,every node/.style={font=\figfont{8.7},inner sep=0pt,text=ReportTheme}]
\foreach \h/\l in {32/Agent,21/Paused simulator,10/RoboRSIBench}{
  \node[anchor=west,font=\figbold{9}] at (0,\h){\l};}
\foreach \a/\b/\txt/\col in {36/70/Act/Sky,70/131/Reason over observation/Fine,131/166/Act/Sky}{
 \fill[\col!20,rounded corners=1mm] (\a,28.5) rectangle (\b-.5,35.5);
 \node at ({.5*(\a+\b)},32){\txt};}
\foreach \a/\b in {36/70,131/166}{
 \fill[Sky!13,rounded corners=1mm] (\a,17.5) rectangle (\b-.5,24.5);
 \node at ({.5*(\a+\b)},21){Physics advances};}
\draw[Fine,densely dashed,rounded corners=1mm] (70.5,17.5) rectangle (130,24.5);
\node[text=Muted] at (100,21){State fixed};
\fill[Mint,rounded corners=1mm] (36,6.5) rectangle (165.5,13.5);
\draw[arr,draw=DeepTeal] (39,10)--(65,10);
\draw[arr,draw=DeepTeal] (134,10)--(162,10);
\node[text=DeepTeal,font=\figbold{8.7}] at (100,10){Physics and event clocks advance};
\foreach \a in {70,131} \draw[guide,dashed] (\a,5.8)--(\a,36);
\draw[arr] (36,3)--(165,3);
\node[anchor=west,text=Muted,font=\figfont{8.3}] at (0,3){Wall-clock time};
\end{tikzpicture}}

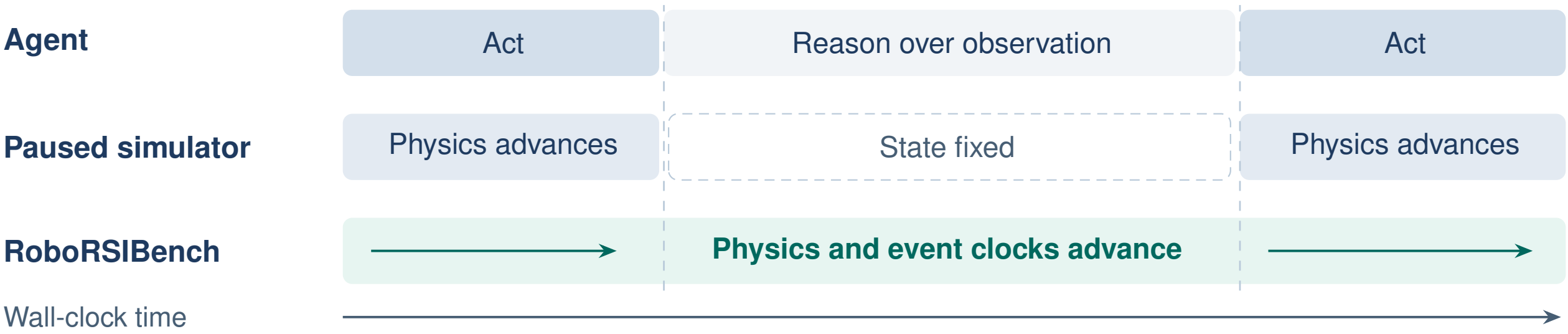
\captionof{figure}{\textbf{The same delay has different physical consequences.} In the middle interval, the agent sends no action. A moving base can still travel and a retrieval window can close. The bars are schematic.}
\label{fig:timing}
\end{minipage}\par

\lead{Dynamic physical interaction}
Several tasks depend on what happens during motion rather than the final pose alone. In Kitchen~C1, the agent takes a jug from a drawer, pours a target amount of oil into a skillet, and sets the jug upright; how much oil lands in the pan depends on both the initial fill level and when the agent tilts the jug back. In Kitchen~A5, the agent tips a potato from one bowl into another containing peas, while the verifier checks whether the potato touches the robot, counter, or floor. Two trajectories end in nearly the same vessel pose can therefore receive very different scores.

\lead{Time-critical manipulation}
Laboratory~C1 imposes a hard deadline on extraction separate from final placement. Once the thermal mixer finishes its cycle, the entire sample tube must be lifted clear of the mixer within $1$s of simulation time before being returned to its rack. Pre-positioning the gripper before the cycle ends makes a decisive difference to meeting this window.

\lead{Mobile manipulation}
Tasks in supermarket and kitchen scenes use a mobile base. In Supermarket B3, the robot picks up a handheld barcode scanner, scans three distinct products, and keeps holding the scanner at the end. Where the base stops determines both whether the arm can reach a shelf and whether the label falls inside the scanner's narrow field of view, coupling navigation directly with tool alignment.

\subsection{Progressive Task Design}
\label{sec:dag}

To test whether practice produces reusable skills rather than narrow trajectory memorization, we structure the tasks into three tiers and connect them with a skill-dependency graph.

\lead{Progressive task hierarchy}
Each domain spans three tiers:
\begin{itemize}
    \item \textbf{Level~A (Foundational).} Single-goal tasks focused on core skills---such as carrying a pot with both arms or taking a drink from the middle shelf of an open freezer---that serve as the roots of each domain graph.
    \item \textbf{Level~B (Extended).} Tasks that widen the scope or constraints of an upstream skill. While Supermarket~A3 simply asks the agent to fill an empty front-row slot on a shelf, B2 requires sorting four rice bags by their printed production dates so the two oldest bags sit in front.
    \item \textbf{Level~C (Compositional).} Multi-stage tasks where earlier steps physically constrain later ones. In Supermarket~C2, opening a hinged freezer door changes the collision geometry and blocks approach paths that worked when the freezer was open.
\end{itemize}

\begin{figure}[!t]
    \centering
    \includegraphics[width=\linewidth]{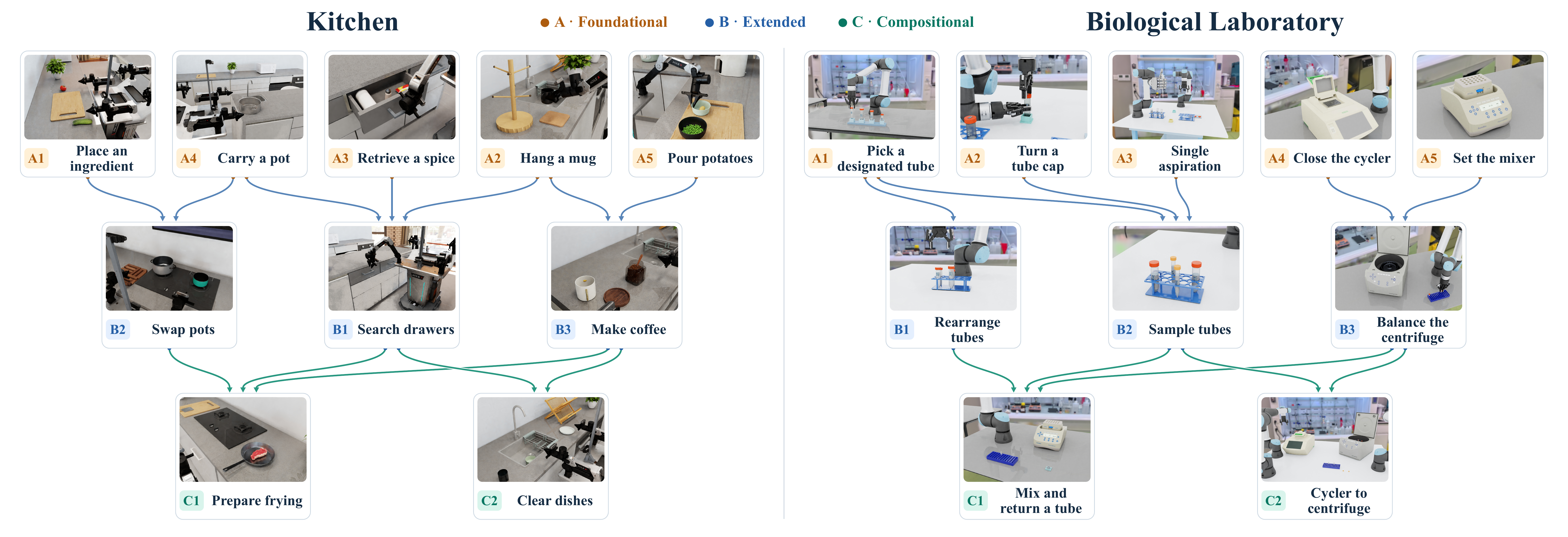}
    \caption{\textbf{Task dependencies in Kitchen and Biological Laboratory.}
    Each panel shows the ten tasks in one domain. Arrows point from direct
    prerequisites to downstream tasks. Figure~\ref{fig:benchmark-design}(a)
    shows the corresponding graph for Supermarket.}
    \label{fig:dag}
\end{figure}

\lead{DAG-based task dependencies}
We represent candidate transfer paths as a directed acyclic graph $G=(V,E)$ formed by the disjoint union of the three domain graphs (Figure~\ref{fig:dag}). A directed edge $(u,t)\in E$ indicates that experience from task $u$ is expected to help on task $t$. For any target task $t$, its direct parents $\mathcal{P}(t)$ and full ancestor set $\operatorname{Anc}(t)$ are
\begin{equation}
 \mathcal{P}(t)=\{u\in V:(u,t)\in E\}, \qquad
 \operatorname{Anc}(t)=\bigcup_{u\in\mathcal{P}(t)}\bigl(\{u\}\cup\operatorname{Anc}(u)\bigr).
 \label{eq:anc}
\end{equation}
Under DAG transfer, $\operatorname{Anc}(t)$ defines the exact pool of prerequisite tasks an agent may practice before being tested on $t$ (with $t$ itself held out). In Supermarket, for example, C2 has direct parents B1 (which depends on A1 and A2) and B3 (which depends on A2--A5), giving C2 seven distinct ancestors with A2 counted once.


Downstream tasks are designed so that upstream solutions must be adapted rather than replayed verbatim. In Supermarket, B1 teaches shelf search inside an open freezer and B3 teaches base positioning while holding a tool, but C2 adds a hinged door: a base pose with a clear view of the drink can block the door's swing arc, forcing the agent to reposition after opening it. Similarly, Kitchen~B3 builds on A2 (hanging a mug on a rack) and A5 (transferring food between bowls), but asks the agent to place a mug on a coaster, spoon coffee granules into it, and return the spoon to its jar---changing both how the mug is placed and how material is transferred.

\subsection{Task Suite}
\label{sec:tasks}

RoboRSIBench contains 30 tasks across Kitchen, Biological Laboratory,
and Supermarket. Table~\ref{tab:task-progressions} traces one path
through each domain's task graph, showing how the demands change from
a foundational operation to a compositional task.

\noindent\begin{minipage}{\linewidth}
\captionof{table}{\textbf{Representative task progressions across domains.}
Each row follows one path through the domain's DAG. A downstream task
can also depend on tasks outside the illustrated path.}
\label{tab:task-progressions}
\tablefont
\begin{tabularx}{\linewidth}{@{}L{27mm}YYY@{}}
\toprule
\thd{Domain} &
\thd{Level A} &
\thd{Level B} &
\thd{Level C} \\
\midrule
Kitchen &
\textcolor{Sky}{\textbf{A2}} Hang a mug by its handle. &
\textcolor{DeepTeal}{\textbf{B3}} Take a mug off the rack and transfer
one scoop of coffee beans into it. &
\textcolor{Plum}{\textbf{C1}} Retrieve the oil dispenser, pour oil into
the pan, add the steak, and move the pan to the stove. \\
\addlinespace[3pt]
Biological Laboratory &
\textcolor{Sky}{\textbf{A1}} Identify a tube by its label and lift it
from the rack. &
\textcolor{DeepTeal}{\textbf{B1}} Move multiple labeled tubes to
specified slots in the requested order. &
\textcolor{Plum}{\textbf{C1}} Run a mixing cycle, retrieve the tube
within 1\,s of completion, and return it to its original slot. \\
\addlinespace[3pt]
Supermarket &
\textcolor{Sky}{\textbf{A1}} Retrieve a specified drink from the
middle shelf of an open freezer. &
\textcolor{DeepTeal}{\textbf{B1}} Search across shelf heights and depths
in the open freezer and retrieve the named drink. &
\textcolor{Plum}{\textbf{C2}} Open the freezer door, make room to
reach inside, and retrieve the named drink. \\
\bottomrule
\end{tabularx}
\end{minipage}\par

At the start of each episode, the environment provides a natural-language
instruction. Some tasks specify an instance-specific target, such as a
product brand, a tube label, or an instrument setting. Others hold the
instruction fixed as the geometry varies. For example, Kitchen~B3 keeps
the same instruction across different mug shapes, requiring the agent to
adapt its grasp and motion under a fixed language goal.

Appendix~\ref{app:bc-keyframes} illustrates all 15 Level~B and Level~C
tasks with representative keyframes. Appendix~\ref{app:task-instructions}
lists the instructions and direct prerequisites for all 30 tasks.

\subsection{Fine-Grained Task Verification and Scoring}
\label{sec:scoring}

A failed attempt might stall before grasping anything or drop an object just before placement. To tell these cases apart during practice, RoboRSIBench pairs a continuous progress score with a binary completion flag.

\lead{Host-side verification}
At each verifier update $k$, the host reads simulator measurements $x_k$ (including ground-truth physical states not exposed to the policy) and simulation time $\tau_k$, updates an internal state $q_k$ tracking stages, events, and timers, and outputs a progress score $r_k$ and completion flag $c_k$:
\begin{equation}
 q_k=F_t(q_{k-1},x_k,\tau_k),\qquad
 r_k=R_t(q_k,x_k)\in[0,100],\qquad
 c_k=C_t(q_k,x_k)\in\{0,1\}.
 \label{eq:check}
\end{equation}
Here $r_k$ aggregates milestone credit, continuous physical metrics, and task-specific bonuses, while $c_k$ (\code{check\_success}) indicates whether all completion criteria hold. Agents see $r_k$ only upon reset or submission during practice; during blind examination, submission reveals no score, and an episode counts as solved only if \code{check\_success} holds when the agent calls \code{done}.

\begin{minipage}{\linewidth}
\captionof{table}{\textbf{Worked example for Supermarket A4.} Each value is the current state score. An attempt reaching \emph{carry} receives 50 points in total.}
\label{tab:crate}
\tablefont
\begin{tabularx}{\linewidth}{@{}rL{24mm}Y@{}}
\toprule
\thd{Score}&\thd{State}&\thd{Physical evidence required to enter the state}\\\midrule
0  & Source & Initial state. The checker tests whether checkout A supports the crate.\\[2pt]
10 & Lift & The crate is in place and supported at A. Both grippers must now lift it.\\[2pt]
50 & Carry & Opposing grips hold the crate clear of both counters. The estimated bottom is more than 2.5\,cm above A and the crate is within 20\,cm of its source in plan view.\\[2pt]
75 & Lower & Both the base and the crate have moved over 4.5\,m. The crate is within 10.5\,cm of B in plan view and remains held or supported there.\\[2pt]
90 & Release & The destination counter supports the crate. Release and settling remain to be verified.\\[2pt]
\rowcolor{Mint}\textbf{100} & \textbf{Finish} & Checkout B supports the stable crate after all finger pads lose contact.\\
\bottomrule
\end{tabularx}
\par\vspace{3pt}
\noindent{\footnotesize\textit{Note.} Loss of the required grip during transport or loss of support during release can enter a failure state worth zero. Thresholds refer to the reference crate verifier.\par}
\end{minipage}\par

\lead{Guiding iterative revision}
Table~\ref{tab:crate} shows an example scoring rubric for crate transfer (Supermarket~A4). Rather than collapsing all failures to zero, milestone scores help an agent localize which phase of a multi-step trajectory broke down---for example, distinguishing a failed grasp from an unstable placement---without revealing ground-truth action corrections.

\lead{Stateful and reversible scoring}
Because $q_k$ retains episode history and evaluates live physics, verifiers enforce event ordering, deduplication (such as ignoring repeated scans of the same barcode in Supermarket~B3), and time windows rather than relying on a single terminal frame. Scores are also non-monotonic: if an object slips, spills, or loses stability before the episode ends, the score drops accordingly so that terminal feedback reflects the actual physical outcome. Detailed scoring rubrics for all 30 tasks are provided in the Appendix.
\section{Evaluation Framework}
\label{sec:framework}

Evaluating recursive self-improvement in embodied agents introduces four structural threats to validity beyond task design: re-implementing heterogeneous agents inside a fixed scaffold confounds agent design with adapter choices; mutable shared workspaces invite cross-task or cross-seed leakage; coupling model latency to action budgets distorts comparisons under continuous physics; and reporting peak practice scores conflates lucky single-trial discovery with reliable, transferable competence. RoboRSIBench addresses these requirements through a host-authoritative architecture (Section~\ref{sec:arch}) paired with a two-stage Playground--Exam evaluation protocol (Section~\ref{sec:play}).

\subsection{System Architecture}
\label{sec:arch}

\begin{figure}[!t]
\centering
\safefig{\begin{tikzpicture}[x=1mm,y=1mm,every node/.style={inner sep=0pt,text=ReportTheme,font=\figfont{8.6}}]
\path[panel,fill=Wash] (0,49) rectangle (61,88);
\path[panel,fill=Mint,draw=DeepTeal!38] (105,49) rectangle (166,88);
\node[font=\figbold{9.6},text=Sky] at (30.5,83){Agent sandbox};
\node[font=\figbold{9.6},text=DeepTeal] at (135.5,83){Simulation runtime};
\foreach \a/\txt in {0/Native agent,105/Isaac Sim}{
  \path[panel,fill=white] (\a+3,65) rectangle (\a+58,78.7);
  \path[panel,fill=white] (\a+3,52) rectangle (\a+58,63);
  \node[font=\figbold{9}] at (\a+30.5,74.5){\txt};}
\node at (30.5,69){Planning, tools and experience};
\node at (135.5,69){Batched worlds and sensors};
\node[font=\figbold{8.6}] at (30.5,57.5){Agent-specific adapter};
\node[font=\figbold{8.6}] at (135.5,57.5){Session and control clock};
\draw[arr,draw=Sky] (61,73)--(105,73);
\node at (83,77){Actions and requests};
\draw[arr,draw=DeepTeal] (105,58)--(61,58);
\node at (83,65){Public observations};
\node at (83,61){and receipts};
\path[panel,fill=white] (0,18) rectangle (166,41);
\draw[guide] (58,20)--(58,39);
\draw[guide] (109,20)--(109,39);
\node[font=\figbold{9.1}] at (29,36){Versioned workspace};
\node at (29,30.5){Commit practice files};
\node at (29,25.5){Fork a copy for each seed};
\node[font=\figbold{9.1}] at (83.5,36){Exam manager};
\node at (83.5,30.5){DAG and version selection};
\node at (83.5,25.5){Scheduling and budgets};
\node[font=\figbold{9.1}] at (137.5,36){Host verifier};
\node at (137.5,30.5){State and event checks};
\node at (137.5,25.5){Progress and success};
\draw[arr,draw=Plum] (19,41)--(19,49);
\draw[arr,draw=Plum] (41,49)--(41,41);
\draw[arr,draw=DeepTeal] (137.5,49)--(137.5,41);
\node[font=\figfont{8.2},text=Muted,anchor=west] at (139.2,45){Private state};
\draw[guide] (29,18)--(29,14)--(137.5,14)--(137.5,18);
\draw[arr] (83.5,18)--(83.5,10.5);
\path[fill=ReportTheme,rounded corners=1.3mm] (0,0) rectangle (166,10);
\node[text=white,font=\figbold{9}] at (83,5){Audit log\qquad Executed steps\quad / \quad Simulation time\quad / \quad Wall time\quad / \quad Model usage};
\end{tikzpicture}}
\caption{\textbf{System architecture.} Each adapter maps its agent's native calls to a common interface. Host services select the starting version, verify the physical outcome and record costs. A practice score crosses the interface only when the agent settles an attempt.}
\label{fig:system}
\end{figure}
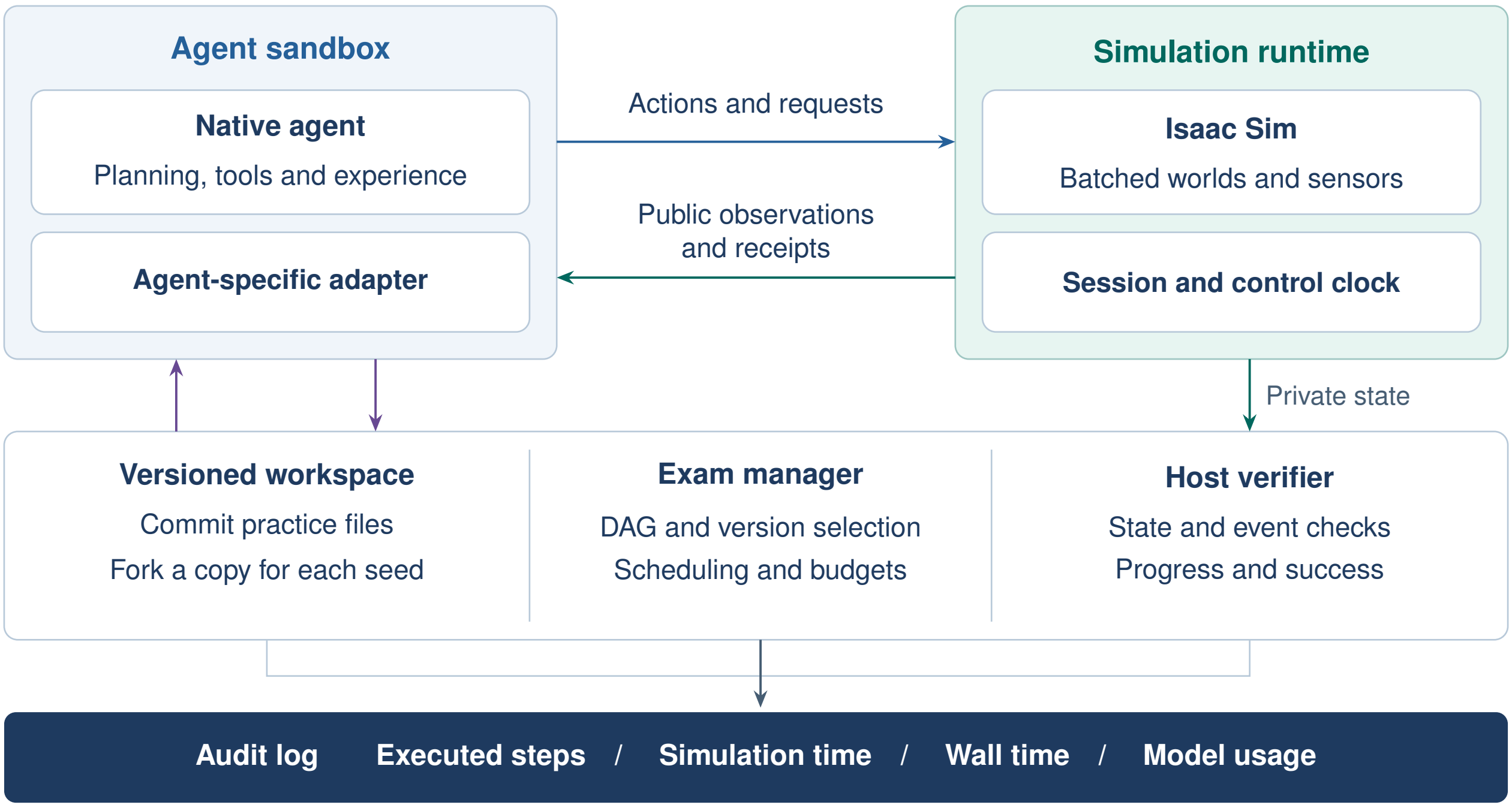

RoboRSIBench draws a strict boundary between host authority, which owns task state, budgets, versioned experience, and verification, and agent autonomy, which owns planning, tool orchestration, and self-revision (Figure~\ref{fig:system}). This boundary rests on three architectural principles.

\lead{Layered modularity}
To keep agent algorithms, evaluation rules, and physics backends decoupled, the platform separates into three layers. At the top, a core orchestration layer manages DAG dependency resolution, budget enforcement, snapshot versioning, and append-only audit and metering ledgers without depending on simulator or agent internals. A simulation runtime layer encapsulates Isaac Sim workers behind a private host control channel, executing batched physics stepping and multi-camera rendering while keeping privileged scene state and verifiers inaccessible to agents.

Between them, an evaluation interface layer pairs each active environment lane with an isolated agent process via a thin, agent-specific adapter over a pre-connected Unix domain socket carrying structured requests and camera payloads. Because adapters translate only the boundary contract, heterogeneous native agents (Section~\ref{sec:experiments}) preserve their own code interpreters, skill libraries, memory stores, and external perception or motion services unchanged. Foundation-model calls route either through metered host inference and coding gateways or through self-reported external endpoints. Across this boundary, agents lazily pull whitelisted observations from the latest committed frame, including remaining step budgets and, on mobile tasks, an ego-centric 2D occupancy map revealed incrementally from the head camera over static geometry. Actions accept joint targets, host-solved end-effector IK poses where enabled, or persistent body-frame base velocities, alongside unified episode-lifecycle controls.

\lead{Inheritable and locked experience}
Let $e\in\mathcal{E}$ denote all inheritable artifacts an agent may accumulate, including executable code, skill libraries, prompts, memories, failure reflections, and harness revisions, starting from the baseline $e_{\varnothing}$. Inside the sandbox, the agent edits an ordinary working directory with no exposed version metadata, preventing direct tampering with version history or external file links. Outside the sandbox, the host maintains a hidden bare Git repository paired with SHA-256 content manifests for every regular file. Completing practice on task $u\in V$ under budget $H_{\mathrm{play}}$ atomically locks the workspace into an immutable commit tagged with its parent digest and cumulative practiced-task set, realizing a budgeted update and sequential lineage:
\begin{align}
 e'&=\mathcal{U}_{u}(e)=\mathcal{U}(e,u;\,H_{\mathrm{play}}),
 \label{eq:update}\\
 e_{\mathcal L}&=(\mathcal U_{u_m}\circ\cdots\circ\mathcal U_{u_1})(e_{\varnothing}).
 \label{eq:lineage}
\end{align}
By default, commits capture the entire workspace tree to support harness-level revisions, while experience-scoped configurations can lock adapter code and version only learned artifacts.

This hidden version tree makes incremental self-improvement tamper-proof, reproducible, and mechanism-agnostic. Once practice finishes, the committed snapshot is permanently locked so no downstream exam or branch can mutate an ancestor. For any target $t\in V$, a valid transfer lineage $\mathcal{L}_T(t)$ visits $\operatorname{Anc}(t)$ (Eq.~\eqref{eq:anc}) in topological order while excluding $t$ and all non-ancestor tasks. To avoid retraining shared prefixes from scratch, the scheduler filters committed revisions whose practiced-task set is a subset of $\operatorname{Anc}(t)$, deterministically selects the compatible prefix with maximal coverage using configuration order to break ties and never conditioning on exam scores, and forks a fresh branch to practice only missing prerequisites. When an intermediate (e.g., Level~B) task serves as both a test target and an upstream prerequisite, its blind exam and its subsequent incremental practice fork independently from the same pre-exam commit, preventing exam rollouts from leaking into downstream lineages. Because distinct topological orderings over $\operatorname{Anc}(t)$ may yield different artifacts, every exam records its exact history $\mathcal{L}_T(t)$. Versioning the opaque workspace tree rather than prescribing a fixed memory schema constrains which tasks an agent sees without constraining how it learns.

\lead{Isolation and independent scoring}
To prevent cross-seed contamination, oracle peeking, and latency bias, the host enforces isolation at both the operating-system and simulation-clock levels. Each agent runs inside an OS-enforced sandbox combining Linux Landlock filesystem restrictions, seccomp syscall filtering, and isolated process namespaces. This confines access strictly to the forked working tree, a private scratch directory, and the public evaluation interface, while hiding simulator internals, verifier code, the hidden Git store, and sibling runs. When parallel seeds share a batched GPU runtime, they retain separate processes, observation rows, step counters, and ephemeral writes.

Outside the sandbox, a single-clock host driver advances continuous physics, privileged physical checks (Section~\ref{sec:scoring}), and append-only audit and token logs independently of agent deliberation. On each tick, the driver batches compatible queued frames across active lanes, uses round-robin dispatch when control types conflict, and substitutes automatic idle hold frames for lanes currently reasoning or reading observations without blocking sibling seeds. Physical dynamics and verifiers therefore continue evolving in simulation time without deducting control steps during deliberation (Figure~\ref{fig:timing}). Action receipts validate payloads and host-side IK feasibility, returning executed step counts, budget deltas, frame references, and explicit validation or IK errors at zero step cost. Receipts confirm control execution only and withhold physical task outcomes such as grasp stability or object slip, requiring agents to verify physical consequences from public observations.

\subsection{Playground--Exam Evaluation Protocol}
\label{sec:play}

Atop this architecture, RoboRSIBench separates autonomous practice (Playground) from locked verification (Exam). Because physics advances continuously during deliberation, the host tracks three orthogonal measures of execution cost (Table~\ref{tab:clocks}) so that foundation models with different inference latencies face identical physical dynamics and equal action budgets.

\begin{minipage}{\linewidth}
\captionof{table}{\textbf{Three measures of execution cost.} Reasoning advances wall-clock and simulation time without consuming control steps.}
\label{tab:clocks}
\tablefont
\begin{tabularx}{\linewidth}{@{}L{32mm}YL{51mm}@{}}
\toprule
\thd{Measure} & \thd{What advances it} & \thd{What it governs}\\\midrule
Control steps & Each agent-issued frame that actually executes, including explicit holds. & Fixed 6,000-step practice and 2,000-step exam budgets.\\[3pt]
Simulation time & Continuous physics during execution, idle reasoning holds, reads, and settling. & Dynamics, contacts, device events, and time windows.\\[3pt]
Wall-clock time & Elapsed real time across inference, planning, execution, and reflection. & Runtime limits and compute cost comparisons.\\
\bottomrule
\end{tabularx}
\end{minipage}\par

\lead{Playground}
On each practice task, the agent receives a cumulative budget of $H_{\mathrm{play}}=6{,}000$ executed control steps shared across all attempts. After $K$ attempts consuming $h_k$ steps each, the remaining allowance is
\begin{equation}
 H_{\mathrm{left}}=6{,}000-\sum_{k=1}^{K} h_k,\qquad H_{\mathrm{left}}\geq 0.
 \label{eq:budget}
\end{equation}
One executed frame costs one step regardless of how many actuation groups move concurrently, whereas rejected or IK-failed commands, automatic idle holds, resets, and settling steps cost zero. No verifier feedback is exposed mid-attempt, preventing step-by-step oracle hill-climbing. Calling \code{done}, \code{give\_up}, or \code{reset} holds active targets for a 30-physics-step settling window, allowing unstable grasps or transient contacts to resolve before the non-monotonic verifier computes the settled progress score $r_T$, and then restarts the scene. With no separate reset quota, the agent trades off short diagnostic runs against full-horizon rollouts and chooses between same-seed resets for controlled failure reproduction and random-seed resets drawn from a training pool disjoint from exam seeds to verify generalization. The agent may call \code{finish} early to commit and lock its workspace in the hidden Git tree; reaching $H_{\mathrm{play}}$ truncates any oversized trajectory and grants a 300\,s read-only grace period to consolidate learned files before the host auto-freezes the workspace.

\lead{Exam}
Because a high peak practice score may reflect a lucky reset or transient interpreter state rather than a durable capability, formal verification evaluates a locked commit on held-out exam seeds. Each seed forks an isolated working tree from that commit and receives one irreversible attempt limited strictly to $H_{\mathrm{exam}}=2{,}000$ executed control steps ($66.7\,\mathrm{s}$ of commanded motion at $30\,\mathrm{Hz}$, or $80\,\mathrm{s}$ at $25\,\mathrm{Hz}$). Resets, online verifier scores, and cross-seed writebacks are disabled; while an agent may still replan or write temporary scripts during execution, all modifications remain confined to that single seed. An accepted \code{done} or \code{give\_up} ends the trial after the 30-step settling window, and reaching $H_{\mathrm{exam}}$ freezes the terminal public observation for bounded read-only declaration. Given terminal physical check $c_T$, autonomous success requires explicit recognition of completion:
\begin{equation}
 y=\mathbf{I}\{\text{accepted declaration is \texttt{done}}\}\,c_T .
 \label{eq:success}
\end{equation}
Reporting $y$ alongside settled progress $r_T$ separates accidental physical satisfaction from reliable autonomous termination. For statistical validity, confirmed policy crashes count as failures, native physics solver failures occurring during execution terminate as failures while retaining the last valid check score, and infrastructure interruptions trigger bounded same-seed retries so that exactly one valid outcome enters each seed's estimate.

\begin{minipage}{\linewidth}
\captionof{table}{\textbf{Controlled learning histories.} Each row starts with the same initial agent. The final column gives the quantity each exam measures.}
\label{tab:regimes}
\tablefont
\begin{tabularx}{\linewidth}{@{}L{32mm}L{49mm}L{28mm}Y@{}}
\toprule
\thd{Regime} &\thd{Playground exposure} &\thd{Exam input}&\thd{Interpretation}\\\midrule
Zero-Shot& No practice &$e_{\varnothing}$ & Initial ability on $t$\\[4pt]
Direct Practice& Practice $t$ from the initial version &$\mathcal U_t(e_{\varnothing})$ & Learning on the target task\\[4pt]
DAG Transfer& Practice the ancestors of $t$ in order &$e_{\mathcal L_T(t)}$ & Reuse on an unseen target\\
\bottomrule
\end{tabularx}
\end{minipage}\par

\lead{Controlled learning regimes}
Combining the hidden lineage tree with Playground and Exam yields the three controlled comparisons in Table~\ref{tab:regimes}: Zero-Shot, Direct Practice, and DAG Transfer, evaluated on matched target instructions, held-out exam seeds, verifiers, and the fixed 2,000-step exam budget. Contrasting DAG Transfer with Zero-Shot isolates whether self-generated experience transfers and composes onto a new task, while Direct Practice provides a single-task learning reference. Two interpretative boundaries apply. First, \emph{unseen} refers strictly to exclusion from an agent's practice history rather than foundation-model pretraining. Second, because practice budgets apply per task, Direct Practice spends at most $6{,}000$ steps on $t$, whereas DAG Transfer can accumulate up to $6{,}000 \cdot \,|\operatorname{Anc}(t)|$ practice steps across ancestors. Higher transfer scores therefore demonstrate cumulative reuse across prerequisites rather than matched-sample efficiency on their own, an exposure difference examined further in Section~\ref{sec:comparison}.
\section{Experiments}
\label{sec:experiments}

Our empirical evaluation centers on two research questions:
\textbf{RQ1:} Can embodied agents reliably improve their performance through autonomous physical practice?
\textbf{RQ2:} Does self-generated experience transfer and compose to unseen, more demanding tasks along a skill-dependency DAG?
To answer both questions, we evaluate two representative embodied RSI agents across all 30 tasks in RoboRSIBench, analyzing foundational practice dynamics (Section~\ref{sec:direct}), cross-task skill transfer (Section~\ref{sec:transfer}), and the trade-off between direct practice and prerequisite transfer (Section~\ref{sec:comparison}).

\subsection{Integrated Agents}
We evaluate two agents that represent distinct non-parametric self-improvement paradigms, connecting each through a thin adapter that preserves its native execution loop, update mechanism, and artifact representation.

\par\noindent\textbf{EmbodiedEvo}~\citep{Li2026EmbodiedEvoSC}
is a code-centric agent that operates through a persistent Python interpreter to inspect public observations, synthesize and refine manipulation routines, and test revisions in the scene. During Playground practice, scene resets change the physical state while keeping the live interpreter namespace intact. Only revisions explicitly written to the working directory are locked into the versioned snapshot and exposed as inherited files to subsequent sessions.

\par\noindent\textbf{RPent}~\citep{Zhang2026HarnessVS}
separates high-level deliberation from low-level motor execution: a planner retrieves experiential memory and delegates motion generation to a frozen LingBot vision-language-action model. Its adapter translates each chunk of 50 bimanual end-effector waypoints into synchronized joint commands. Across practice trials, the planner records reusable lessons and task-specific execution recipes distilled from successful trajectories.

\subsection{Experimental Setup}
\label{sec:setup}

For every agent and target task, all evaluated regimes share the same initial baseline snapshot, model configuration, observation profile, control interface, and matched held-out exam seeds, with practice seeds strictly disjoint from exam seeds. Both agents are evaluated on all 15 Level~A foundational tasks in Playground mode, all 15 unseen Level~B and Level~C targets under both Zero-Shot and DAG Transfer, and the five Supermarket Level~B/C targets under Direct Practice. Every exam evaluation spans five matched held-out seeds ($|S_t|=5$), totaling 75 blind exam trials per regime per agent across the full transfer suite. All runs log hardware, software and model versions, commit digests, executed control steps, simulation and wall-clock durations, and token usage.

Let $S_t$ denote the matched exam seeds for target $t$, and let $g\in\{Z,D,T\}$ index the Zero-Shot, Direct Practice, and DAG Transfer regimes. For a fixed agent, we report mean terminal progress $P_g(t)$ in points (0--100) and autonomous success rate $\mathrm{SR}_g(t)$ in percent:
\begin{equation}
 P_g(t)=\frac{1}{|S_t|}\sum_{s\in S_t} r_{gts},\qquad
 \mathrm{SR}_g(t)=\frac{100}{|S_t|}\sum_{s\in S_t} y_{gts},
 \label{eq:metrics}
\end{equation}
where $r_{gts}$ is the settled verifier progress score and $y_{gts}$ is the autonomous completion indicator from Eq.~\eqref{eq:success}. Domain-level and overall aggregates weight all included tasks equally.

\subsection{Autonomous Self-Improvement}
\label{sec:direct}

To examine RQ1, we first study autonomous practice on all 15 Level~A foundational tasks starting from each agent's baseline snapshot $e_{\varnothing}$, tracking the first settled attempt, peak score achieved anywhere within the 6,000-step budget, and final settled score before submission (Table~\ref{tab:practice}). Both agents demonstrate substantial online discovery: each improves beyond its initial attempt on 9 of 15 tasks and reaches a perfect peak score of 100 on 10 of 15 tasks, raising macro-averaged scores from 44.7 to 88.0 for EmbodiedEvo and from 42.7 to 83.7 for RPent. At the same time, high-precision contact and timing primitives remain challenging even with 6,000 steps; for example, both agents plateau at a peak of 30 on Biological Laboratory~A3, while EmbodiedEvo peaks at 50 on Supermarket~A2 and RPent peaks at 40 on Kitchen~A2 and 45 on Supermarket~A5.

\par\noindent
\begin{minipage}{\linewidth}
\captionof{table}{\textbf{Foundational tasks.} First, peak, and last practice scores (0--100). First is the initial episode's settled score. The peak may come from an earlier seed.}\label{tab:practice}
\centering
\resultfont{1.00}
\setlength{\tabcolsep}{4pt}
\begin{tabular*}{0.70\linewidth}{@{\extracolsep{\fill}}l*{3}{c}@{\hspace{1.2em}}*{3}{c}@{}}
\toprule
\thd{Task} & \multicolumn{3}{c}{\thd{EmbodiedEvo}} & \multicolumn{3}{c}{\thd{RPent}}\\
\cmidrule(lr){2-4}\cmidrule(lr){5-7} 
& First & Peak & Last & First & Peak & Last\\\midrule
\rowcolor{Wash}\multicolumn{7}{l}{\thd{Kitchen}}\\
\textcolor{Sky}{\textbf{A1}} & 100 & 100 & 100 & 30 & 100 & 100\\
\textcolor{Sky}{\textbf{A2}} & 100 & 100 & 100 & 40 & 40 & 40\\
\textcolor{Sky}{\textbf{A3}} & 100 & 100 & 100 & 80 & 100 & 100\\
\textcolor{Sky}{\textbf{A4}} & 0 & 75 & 0 & 0 & 100 & 100\\
\textcolor{Sky}{\textbf{A5}} & 80 & 80 & 80 & 100 & 100 & 100\\
\rowcolor{Wash}\multicolumn{7}{l}{\thd{Biological Laboratory}}\\
\textcolor{Sky}{\textbf{A1}} & 100 & 100 & 100 & 100 & 100 & 100\\
\textcolor{Sky}{\textbf{A2}} & 0 & 100 & 100 & 0 & 60 & 0\\
\textcolor{Sky}{\textbf{A3}} & 0 & 30 & 30 & 30 & 30 & 30\\
\textcolor{Sky}{\textbf{A4}} & 0 & 100 & 100 & 100 & 100 & 100\\
\textcolor{Sky}{\textbf{A5}} & 100 & 100 & 100 & 0 & 100 & 100\\
\rowcolor{Wash}\multicolumn{7}{l}{\thd{Supermarket}}\\
\textcolor{Sky}{\textbf{A1}} & 20 & 100 & 20 & 20 & 100 & 100\\
\textcolor{Sky}{\textbf{A2}} & 0 & 50 & 30 & 100 & 100 & 100\\
\textcolor{Sky}{\textbf{A3}} & 20 & 100 & 20 & 20 & 80 & 48\\
\textcolor{Sky}{\textbf{A4}} & 50 & 100 & 10 & 10 & 100 & 75\\
\textcolor{Sky}{\textbf{A5}} & 0 & 85 & 0 & 10 & 45 & 45\\
\bottomrule
\end{tabular*}
\end{minipage}\par

Comparing peak and final practice scores exposes a pronounced gap between transient discovery and stable retention. For EmbodiedEvo, the final settled attempt falls below the peak on 6 of 15 foundational tasks, pulling its macro-mean down from 88.0 at peak to 59.3 at submission. This instability is most acute in Supermarket, where EmbodiedEvo achieves an 87.0 peak mean across A1--A5 (reaching 100 on three tasks) yet finishes with a last-attempt mean of only 16.0, declining on every task after switching seeds or revising scripts. RPent retains practice gains more consistently, dropping below its peak on 3 of 15 tasks (75.9 final mean versus 83.7 peak, with 9 tasks finishing at 100 compared with 7 for EmbodiedEvo), though regressions still occur on Laboratory~A2 (60 to 0) and Supermarket~A3 and A4. These trajectories confirm that peak practice scores alone overstate reliable competence.

Because a practice solution can depend on transient interpreter state or overfitting to training seeds, we next evaluate locked snapshots submitted after Direct Practice on matched held-out exam seeds across the five Supermarket Level~B/C tasks (Table~\ref{tab:direct}). Direct Practice raises macro-averaged autonomous SR from 8.0\% to 24.0\% (+16.0 percentage points) for EmbodiedEvo and from 12.0\% to 20.0\% (+8.0 percentage points) for RPent. However, improvements are uneven and accompanied by per-task regressions. EmbodiedEvo surges from 0\% to 80\% on B2 and from 20\% to 40\% on C1, yet regresses from 20\% to 0\% on B1. RPent gains on B1 (0\% to 40\%) and B3 (0\% to 20\%), yet drops from 60\% to 40\% on C1, indicating that repeated single-task iteration can specialize a policy to practice instances at the expense of held-out generalization. Neither agent completes the closed-freezer challenge C2 under either regime.

\begin{table}[!htb]
\centering
\begin{minipage}{0.78\linewidth}
\captionof{table}{\textbf{Zero-shot and direct-practice success rates in Supermarket.} Autonomous success rate (\%) on five matched exam seeds per task.}\label{tab:direct}
\resultfont{1.07}
\begin{tabular*}{\linewidth}{@{\extracolsep{\fill}}l*{4}{c}@{}}
\toprule
\thd{Task} & \multicolumn{2}{c}{\thd{EmbodiedEvo}} & \multicolumn{2}{c}{\thd{RPent}}\\
\cmidrule(lr){2-3}\cmidrule(lr){4-5} 
& Zero-Shot & Direct Practice & Zero-Shot & Direct Practice\\\midrule
\textcolor{DeepTeal}{\textbf{B1}} & 20 & 0 & 0 & 40\\
\textcolor{DeepTeal}{\textbf{B2}} & 0 & 80 & 0 & 0\\
\textcolor{DeepTeal}{\textbf{B3}} & 0 & 0 & 0 & 20\\
\textcolor{Plum}{\textbf{C1}} & 20 & 40 & 60 & 40\\
\textcolor{Plum}{\textbf{C2}} & 0 & 0 & 0 & 0\\
\bottomrule
\end{tabular*}
\par\vspace{3pt}
\noindent{\footnotesize\textit{Note.} Direct Practice was evaluated only on the five Supermarket tasks.\par}
\end{minipage}\par

\end{table}

\subsection{Progressive Skill Transfer}
\label{sec:transfer}

To address RQ2, we evaluate whether experience accumulated strictly on DAG prerequisites transfers to unseen downstream tasks. Table~\ref{tab:transfer} compares each agent's frozen post-prerequisite snapshot under DAG Transfer against its Zero-Shot baseline on the same five held-out seeds per target across all 15 Level~B and Level~C tasks. Macro-averaged over all 15 targets, both agents achieve an identical net gain of +5.3 percentage points in autonomous SR, rising from 10.7\% to 16.0\% for EmbodiedEvo and from 18.7\% to 24.0\% for RPent. Mean terminal progress increases by +8.3 points for EmbodiedEvo (25.9 to 34.2) and +3.7 points for RPent (32.5 to 36.2).

\begin{table}[!htb]
\centering
\begin{minipage}{\linewidth}
\captionof{table}{\textbf{Transfer to unseen targets.} Each cell reports mean progress score and autonomous success rate as Score/SR(\%).}\label{tab:transfer}
\resultfont{1.08}
\begin{tabular*}{\linewidth}{@{\extracolsep{\fill}}l*{4}{c}@{}}
\toprule
\thd{Task} & \multicolumn{2}{c}{\thd{EmbodiedEvo}} & \multicolumn{2}{c}{\thd{RPent}}\\
\cmidrule(lr){2-3}\cmidrule(lr){4-5} 
& Zero-Shot (Score/SR) & DAG Transfer (Score/SR) & Zero-Shot (Score/SR) & DAG Transfer (Score/SR)\\\midrule
\rowcolor{Wash}\multicolumn{5}{l}{\thd{Kitchen}}\\
\textcolor{DeepTeal}{\textbf{B1}} & 64.0/0 & 88.0/80 & 76.0/60 & 100.0/100\\
\textcolor{DeepTeal}{\textbf{B2}} & 59.0/20 & 81.0/60 & 58.0/40 & 65.0/20\\
\textcolor{DeepTeal}{\textbf{B3}} & 61.2/20 & 36.0/0 & 54.4/20 & 27.6/0\\
\textcolor{Plum}{\textbf{C1}} & 13.0/0 & 16.0/0 & 10.0/0 & 13.0/0\\
\textcolor{Plum}{\textbf{C2}} & 24.0/0 & 56.0/20 & 42.7/0 & 41.3/0\\
\rowcolor{Wash}\multicolumn{5}{l}{\thd{Biological Laboratory}}\\
\textcolor{DeepTeal}{\textbf{B1}} & 89.3/80 & 52.7/20 & 100.0/100 & 100.0/100\\
\textcolor{DeepTeal}{\textbf{B2}} & 0.0/0 & 0.0/0 & 0.0/0 & 5.0/0\\
\textcolor{DeepTeal}{\textbf{B3}} & 7.4/0 & 5.0/0 & 6.2/0 & 3.2/0\\
\textcolor{Plum}{\textbf{C1}} & 0.0/0 & 12.0/0 & 0.0/0 & 0.0/0\\
\textcolor{Plum}{\textbf{C2}} & 0.0/0 & 0.0/0 & 0.0/0 & 0.0/0\\
\rowcolor{Wash}\multicolumn{5}{l}{\thd{Supermarket}}\\
\textcolor{DeepTeal}{\textbf{B1}} & 20.0/20 & 20.0/0 & 32.0/0 & 68.0/60\\
\textcolor{DeepTeal}{\textbf{B2}} & 0.0/0 & 0.0/0 & 0.0/0 & 0.0/0\\
\textcolor{DeepTeal}{\textbf{B3}} & 4.0/0 & 46.4/0 & 20.0/0 & 20.0/0\\
\textcolor{Plum}{\textbf{C1}} & 20.0/20 & 68.0/60 & 60.0/60 & 76.0/80\\
\textcolor{Plum}{\textbf{C2}} & 26.4/0 & 32.0/0 & 28.0/0 & 24.0/0\\
\bottomrule
\end{tabular*}
\end{minipage}\par

\end{table}

Aggregate gains mask strong domain-level divergence and contrasting transfer patterns between the two agents. EmbodiedEvo realizes its largest completion gains in Kitchen, where scene mean SR quadruples from 8.0\% to 32.0\% (driven by B1 rising from 0\% to 80\%, B2 from 20\% to 60\%, and C2 from 0\% to 20\%), accompanied by a net increase in Supermarket from 8.0\% to 12.0\% as C1 triples from 20\% to 60\% despite B1 falling from 20\% to 0\%. By contrast, RPent's entire net SR gain comes from Supermarket, where scene mean SR rises from 12.0\% to 28.0\% (with B1 climbing from 0\% to 60\% and C1 from 60\% to 80\%). In Kitchen, RPent's improvement on B1 (60\% to 100\%) is offset by regressions on B2 (40\% to 20\%) and B3 (20\% to 0\%), leaving its scene mean unchanged at 24.0\%. Crucially, upstream experience can also trigger negative transfer. In the Biological Laboratory, EmbodiedEvo's B1 completion rate drops from 80\% to 20\% (progress 89.3 to 52.7), lowering the scene mean from 16.0\% to 4.0\%, whereas RPent preserves its zero-shot completion profile across all five laboratory tasks (20.0\% mean SR). Both agents likewise regress on Kitchen~B3 (EmbodiedEvo from 61.2/20\% to 36.0/0\%; RPent from 54.4/20\% to 27.6/0\%), reflecting the difficulty of adapting upstream routines when a downstream task reverses an earlier interaction pattern (Section~\ref{sec:dag}).

Graded progress scores reveal substantial transfer breadth even when full end-to-end completion remains out of reach. Across all 15 targets, DAG Transfer improves mean progress over Zero-Shot on 8 targets for EmbodiedEvo (3 of 9 Level~B and 5 of 6 Level~C, with 3 regressions) and on 6 targets for RPent (4 of 9 Level~B and 2 of 6 Level~C, with 4 regressions). Supermarket yields the largest scene-level progress gain for both agents (+19.2 points for EmbodiedEvo, from 14.1 to 33.3; +9.6 points for RPent, from 28.0 to 37.6), including large sub-stage advances on incomplete tasks such as EmbodiedEvo on Supermarket~B3 (4.0 to 46.4 points at 0\% SR) and Biological Laboratory~C1 (0.0 to 12.0 points). Nevertheless, both agents remain at 0\% SR across both regimes on eight demanding targets spanning Kitchen~C1, Supermarket~B2, B3, and C2, and Biological Laboratory~B2, B3, C1, and C2, underscoring substantial headroom for stronger self-improving embodied agents.

\subsection{Direct Practice vs.\ DAG Transfer}
\label{sec:comparison}

Direct Practice provides a controlled reference for interpreting how much of a target's learnable gain is recovered from prerequisite experience alone. Measuring both effects relative to the same Zero-Shot baseline on target $t$, we define the direct gain $\Delta_D(t)$, transfer gain $\Delta_T(t)$, and skill transfer rate $\mathrm{STR}(t)$ as
\begin{equation}
 \Delta_D(t)=P_D(t)-P_Z(t),\qquad
 \Delta_T(t)=P_T(t)-P_Z(t),\qquad
 \mathrm{STR}(t)=\frac{\Delta_T(t)}{\Delta_D(t)}
 \quad\text{if }\Delta_D(t)>0.
 \label{eq:str}
\end{equation}
When $\Delta_D(t)>0$, $\mathrm{STR}(t)=0$ indicates no transfer, values in $(0,1)$ give the fraction of direct-practice progress recovered through prerequisites, values above 1 indicate that prerequisite practice outperforms direct target practice, and negative values indicate regression below Zero-Shot. Whenever $\Delta_D(t)\leq 0$, STR is left undefined and both point differences are reported directly.

Comparing Table~\ref{tab:direct} with Table~\ref{tab:transfer} across the five Supermarket targets reveals that neither regime uniformly dominates; instead, their relative advantage depends on task structure and agent update style. For EmbodiedEvo, Direct Practice achieves a higher mean SR overall (24.0\% versus 12.0\% for DAG Transfer), driven primarily by B2 (80\% versus 0\%), where expiration-date inspection introduces a new visual criterion absent from its sole ancestor A3. On the compositional task C1, however, DAG Transfer outperforms Direct Practice (60\% versus 40\% SR). For RPent, DAG Transfer surpasses Direct Practice overall in Supermarket (28.0\% versus 20.0\% mean SR), outperforming direct training on both B1 (60\% versus 40\%) and C1 (80\% versus 40\%, where Direct Practice dropped below Zero-Shot's 60\%), whereas Direct Practice achieves a single-task edge on B3 (20\% versus 0\%).

The Supermarket~B3 trajectory of EmbodiedEvo illustrates how STR captures partial-progress transfer that binary success rates miss (Table~\ref{tab:interpret}). From a Zero-Shot mean of 4.0 points, Direct Practice stabilizes every held-out seed at 20.0 points ($\Delta_D=16.0$), whereas DAG Transfer reaches 48 or 72 points on three of the five seeds for a mean of 46.4 points ($\Delta_T=42.4$), yielding $\mathrm{STR}=42.4/16.0=2.65$. Although autonomous SR remains 0/5 in all three regimes, prerequisite practice enables the agent to progress more than twice as far through the mobile scanning task as direct practice on B3 alone.

\par\noindent\begin{minipage}{\linewidth}
\captionof{table}{\textbf{EmbodiedEvo on Supermarket B3.} Settled progress (0--100) on five matched exam seeds under each practice history. Successes count autonomous completions.}\label{tab:interpret}
\tablefont
\begin{tabular*}{\linewidth}{@{\extracolsep{\fill}}l*{5}{c}rc@{}}
\toprule
\thd{Practice history} & \multicolumn{5}{c}{\thd{Exam seed}} & \thd{Mean progress} & \thd{Successes}\\
\cmidrule(lr){2-6} 
& 2234 & 2235 & 2236 & 2237 & 2238 & & \\
\midrule
Zero-Shot        &  0 & 20 &  0 &  0 &  0 &  4.0 & 0/5\\
Direct Practice  & 20 & 20 & 20 & 20 & 20 & 20.0 & 0/5\\
DAG Transfer     & 20 & 20 & 72 & 48 & 72 & 46.4 & 0/5\\
\bottomrule
\end{tabular*}
\end{minipage}\par 

Two methodological caveats govern the interpretation of cross-regime comparisons. First, small positive values of $\Delta_D(t)$ can make the ratio $\mathrm{STR}(t)$ sensitive to individual seeds, which is why we report $\Delta_D$ and $\Delta_T$ alongside STR and note that seed-paired resampling estimates uncertainty conditional on a fixed snapshot (whereas estimating training-run variance requires independent practice histories). Second, because practice budgets apply per task, Direct Practice spends at most 6,000 control steps on $t$, whereas DAG Transfer can accumulate up to $6{,}000\cdot\,|\operatorname{Anc}(t)|$ steps across prerequisites. An STR above one therefore demonstrates effective cumulative reuse from simpler upstream tasks rather than matched-budget sample efficiency on its own.

\subsection{Key Empirical Findings}
\label{sec:findings}

\lead{Discovery, retention, and overfitting}
Reaching a high score once during practice documents discovery, yet peak scores routinely diverge from final practice performance (especially in Supermarket, where EmbodiedEvo's macro-mean falls from 87.0 at peak to 16.0 on the final attempt) and repeated single-task iteration can still degrade held-out execution through overfitting (such as EmbodiedEvo on Supermarket~B1 and RPent on Supermarket~C1). Evaluating frozen commits on matched held-out seeds is therefore indispensable for separating durable competence from transient practice artifacts. Establishing long-term retention across multi-stage updates would further require re-evaluating earlier tasks on their held-out seeds after subsequent learning.

\lead{Selective transfer and negative regressions}
Cross-task experience transfer produces selective, metric-sensitive gains rather than monotonic improvement. Prerequisite practice raises macro-averaged autonomous completion by +5.3 percentage points for both agents and can outperform single-task direct practice on compositional targets such as Supermarket~C1 (and across Supermarket overall for RPent). Graded progress scores also capture meaningful sub-stage transfer before full end-to-end completion emerges, as illustrated by EmbodiedEvo's gain from 4.0 to 46.4 points on Supermarket~B3 despite zero completions. At the same time, inherited routines can actively harm unseen targets whose interaction dynamics diverge from or reverse upstream skills (notably Biological Laboratory~B1 for EmbodiedEvo and Kitchen~B3 for both agents), underscoring the necessity of reporting both progress and autonomous completion across per-task held-out trials.

\lead{Task-level vs.\ recursive self-improvement}
Current gains reflect task-level self-improvement rather than full recursive self-improvement. Both baselines improve downstream performance by updating code, skills, or experiential memory within fixed, predefined learning workflows. True recursive self-improvement goes a step further: an agent should also use evidence from prior runs to revise how it practices, diagnoses failures, validates candidate skills, and decides what to retain, so that the revised workflow accelerates learning on subsequent tasks under comparable budgets. RoboRSIBench's versioned workspace and controlled lineage protocol are designed to evaluate both regimes directly.
\section{Conclusion}
\label{sec:discussion}

We introduced RoboRSIBench, a continuous physical manipulation benchmark and host-authoritative evaluation framework designed to separate genuine, transferable capability growth from single-task overfitting in embodied agents. The benchmark spans 30 dynamic, time-critical, and mobile manipulation tasks across Kitchen, Biological Laboratory, and Supermarket domains, organized into a three-tier skill-dependency DAG with fine-grained, history-aware physical verification. Supporting this task suite is a modular evaluation architecture that decouples core orchestration, thin agent adapters, and continuous Isaac Sim workers, combining OS-level sandboxing, single-clock stepping independent of deliberation latency, and a hidden Git-backed version tree that locks and branches workspace experience without leakage. Through a controlled Playground--Exam protocol contrasting Zero-Shot, Direct Practice, and DAG Transfer on matched held-out seeds, RoboRSIBench turns an agent's autonomous practice history into an explicit, auditable experimental variable.

Evaluations of two contrasting agents across all 30 tasks, code-centric EmbodiedEvo and memory-guided VLA planner RPent, reveal both clear progress and open challenges. Autonomous practice enables strong skill discovery and net positive transfer to unseen downstream tasks, even outperforming direct single-task practice on compositional problems. At the same time, peak-to-final retention drops, single-task overfitting, domain-dependent negative transfer, and a sizable set of unsolved tasks show that current systems achieve task-level adaptation within fixed workflows rather than full recursive self-improvement. Moving forward, RoboRSIBench provides a reproducible foundation for studying workflow-level self-revision, causal skill-dependency ablations, and transfer to physical robots.
\begingroup
\renewcommand{\bibfont}{\fontsize{9.0}{10.6}\selectfont}
\setlength{\bibsep}{4.1pt plus 0.2pt}
\bibliographystyle{plainnat}
\bibliography{references}
\endgroup
\clearpage
\clearpage
\appendix

\section{Keyframes for Extended and Compositional Tasks}
\label{app:bc-keyframes}

Figures~\ref{fig:bc-kitchen}--\ref{fig:bc-supermarket} show four
keyframes for each of the 15 Level~B and Level~C tasks. Read each task
column from top to bottom. The illustrations include staged views and
assisted replays.

\subsection{Kitchen}

\noindent\begin{minipage}{\linewidth}
\centering
\includegraphics[width=\linewidth]
  {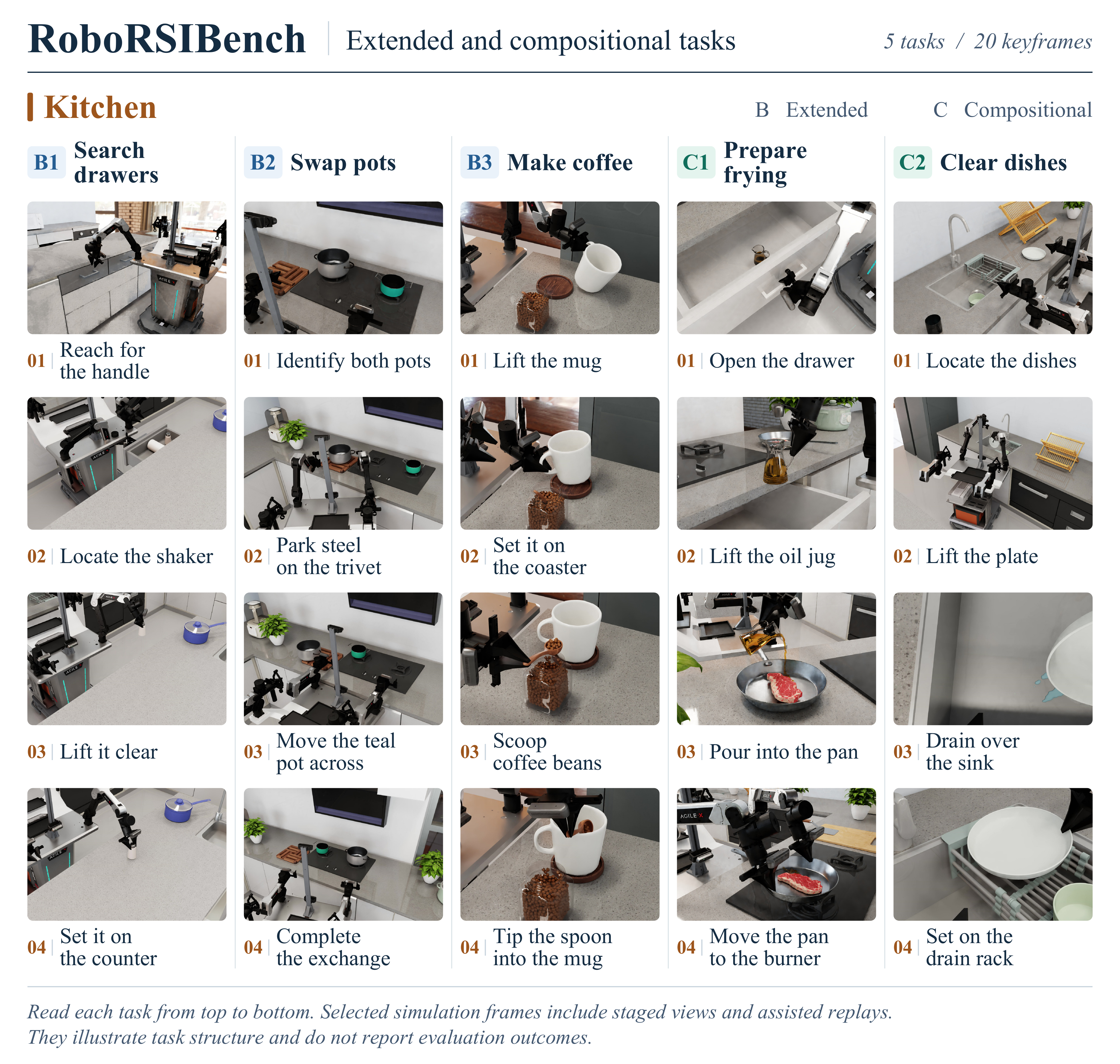}
\captionof{figure}{\textbf{Kitchen.} Keyframes for the three extended
tasks and two compositional tasks.}
\label{fig:bc-kitchen}
\end{minipage}\par

\clearpage
\subsection{Biological Laboratory}

\noindent\begin{minipage}{\linewidth}
\centering
\includegraphics[width=\linewidth]
  {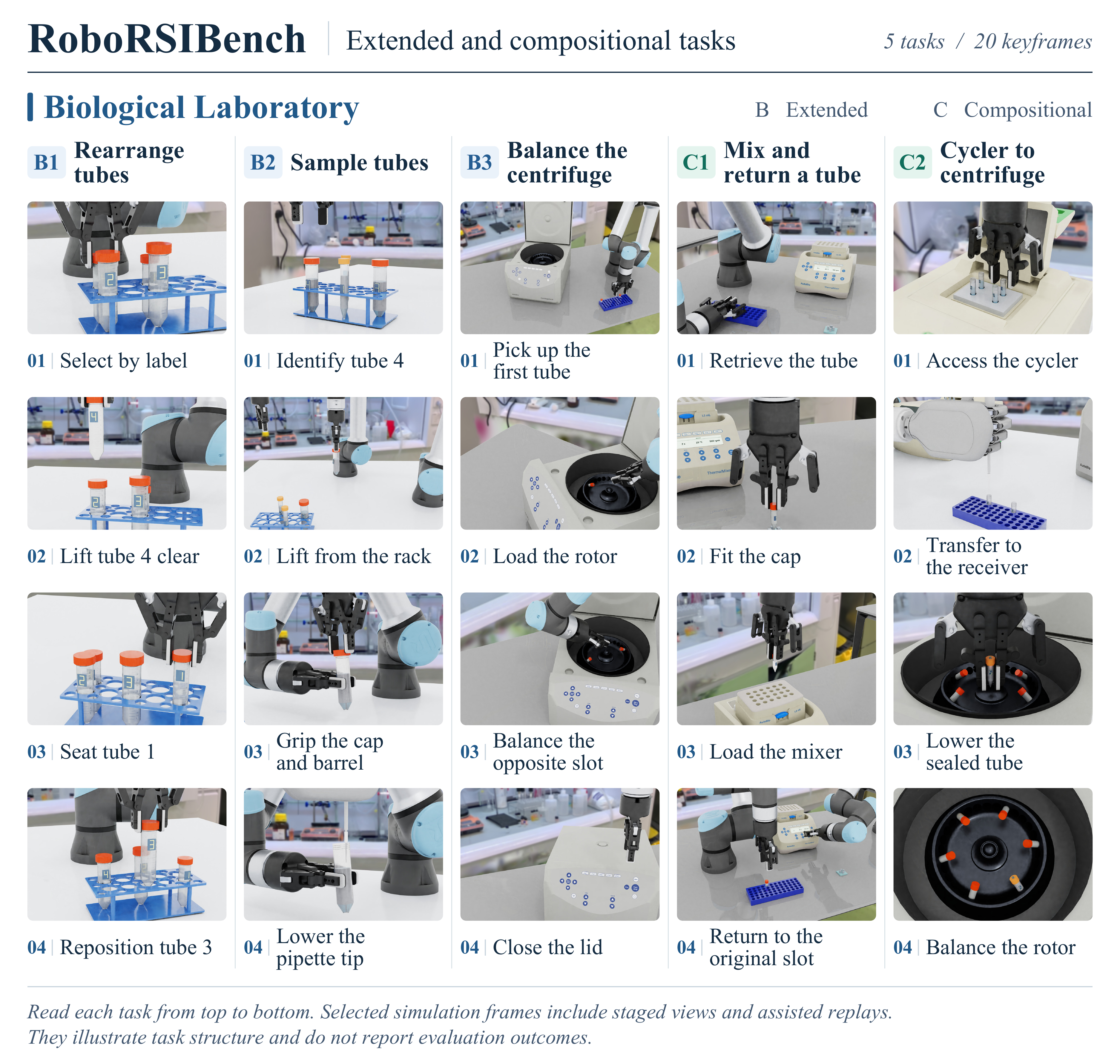}
\captionof{figure}{\textbf{Biological Laboratory.} Keyframes for the
three extended tasks and two compositional tasks.}
\label{fig:bc-laboratory}
\end{minipage}\par

\clearpage
\subsection{Supermarket}

\noindent\begin{minipage}{\linewidth}
\centering
\includegraphics[width=\linewidth]
  {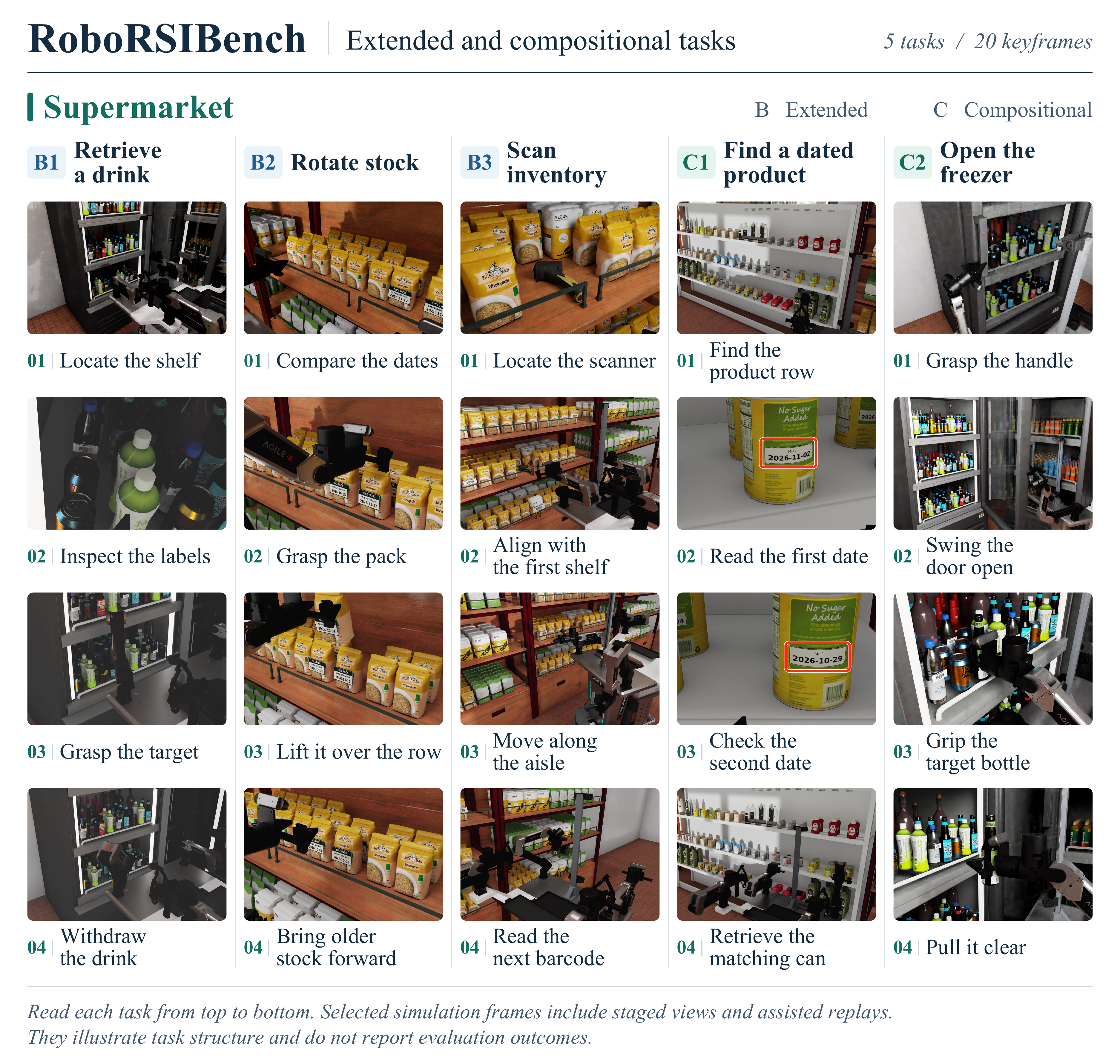}
\captionof{figure}{\textbf{Supermarket.} Keyframes for the three extended
tasks and two compositional tasks.}
\label{fig:bc-supermarket}
\end{minipage}\par

\clearpage
\section{Task Instructions and Prerequisites}
\label{app:task-instructions}

Tables~\ref{tab:kitchen}--\ref{tab:supermarket} summarize the instructions
for all 30 tasks. Task IDs are local to each domain. The prerequisites
column lists the direct parents $\mathcal{P}(t)$ of each task in its
domain's DAG. A dash marks a Level~A task with no prerequisites.


\begin{minipage}{\linewidth}
\captionof{table}{\textbf{Kitchen.} Object handling, articulated storage and food preparation.}\label{tab:kitchen}
\taskfont\begin{tabularx}{\linewidth}{@{}lL{36mm}YL{23mm}@{}}\toprule
\thd{ID}&\thd{Task name}&\thd{Instruction}&\thd{Prerequisites}\\\midrule
\textcolor{Sky}{\textbf{A1}} & Place an ingredient & Place the specified tomato or cucumber on the usable area of the cutting board. & \na \\
\textcolor{Sky}{\textbf{A2}} & Hang a mug & Pick up the mug and hang it securely by its handle. & \na \\
\textcolor{Sky}{\textbf{A3}} & Retrieve a spice & Open the middle drawer, take out the requested spice and close the drawer. & \na \\
\textcolor{Sky}{\textbf{A4}} & Carry a pot & Use both arms to move the pot upright to the designated position on the stove. & \na \\
\textcolor{Sky}{\textbf{A5}} & Pour potatoes & Pour the potatoes into the bowl of peas without spilling or touching the ingredients directly. & \na \\
\addlinespace[1.6pt]\textcolor{DeepTeal}{\textbf{B1}} & Search drawers & Find the requested item across three drawers and place it on the kitchen island. & A2, A3, A4 \\
\textcolor{DeepTeal}{\textbf{B2}} & Swap pots & Swap the positions of two pots, using the trivet as temporary support. & A1, A4 \\
\textcolor{DeepTeal}{\textbf{B3}} & Make coffee & Take a mug off the rack and pour one scoop of coffee beans into it. & A2, A5 \\
\addlinespace[1.6pt]\textcolor{Plum}{\textbf{C1}} & Prepare for frying & Retrieve the oil dispenser, pour half the oil into the pan, add the steak and move the pan to the stove. & B1, B2, B3 \\
\textcolor{Plum}{\textbf{C2}} & Clear dishes & Empty five dishes over the sink and put the plates, bowls and mugs in their designated drying locations. & B1, B3 \\
\bottomrule\end{tabularx}
\end{minipage}\par


\begin{minipage}{\linewidth}
\captionof{table}{\textbf{Biological Laboratory.} Instrument controls, object sequences and time windows.}\label{tab:laboratory}
\taskfont\begin{tabularx}{\linewidth}{@{}lL{36mm}YL{23mm}@{}}\toprule
\thd{ID}&\thd{Task name}&\thd{Instruction}&\thd{Prerequisites}\\\midrule
\textcolor{Sky}{\textbf{A1}} & Pick a specified tube & Identify the tube by its label and lift it from the rack without disturbing the others. & \na \\
\textcolor{Sky}{\textbf{A2}} & Turn a tube cap & Use the two arms and the fixed holder to turn the designated cap in the requested direction. & \na \\
\textcolor{Sky}{\textbf{A3}} & Single aspiration & Complete one simulated aspiration with the pipette and withdraw the tip. & \na \\
\textcolor{Sky}{\textbf{A4}} & Close the cycler & Close and latch the thermal cycler lid, then tighten the pressure knob. & \na \\
\textcolor{Sky}{\textbf{A5}} & Set the mixer & Set the mixer speed, temperature and duration. Check the displayed settings. & \na \\
\addlinespace[1.6pt]\textcolor{DeepTeal}{\textbf{B1}} & Rearrange tubes & Move the labeled tubes to their designated slots in the requested order. & A1 \\
\textcolor{DeepTeal}{\textbf{B2}} & Sample tubes & Uncap, sample, recap and return each of the two specified tubes to its original slot in sequence. & A1, A2, A3 \\
\textcolor{DeepTeal}{\textbf{B3}} & Balance a centrifuge & Load the capped tubes in a balanced arrangement, secure the lid and start the instrument. & A4, A5 \\
\addlinespace[1.6pt]\textcolor{Plum}{\textbf{C1}} & Mix and return a tube & Run the requested mixing cycle. Retrieve the tube within 1 s of completion and return it to its original slot. & B1, B2, B3 \\
\textcolor{Plum}{\textbf{C2}} & Cycler to centrifuge & Retrieve the tube within 5 s of the cycler signal. Transfer the sample and start the balanced centrifuge. & B2, B3 \\
\bottomrule\end{tabularx}
\end{minipage}\par


\begin{minipage}{\linewidth}
\captionof{table}{\textbf{Supermarket.} Retail tasks with fixed and mobile bases.}\label{tab:supermarket}
\taskfont\begin{tabularx}{\linewidth}{@{}lL{36mm}YL{23mm}@{}}\toprule
\thd{ID}&\thd{Task name}&\thd{Instruction}&\thd{Prerequisites}\\\midrule
\textcolor{Sky}{\textbf{A1}} & Fixed-region retrieval & Take the specified drink from the middle shelf of the open freezer and hold it completely outside. & \na \\
\textcolor{Sky}{\textbf{A2}} & Sort misplaced drinks & Move the front bottle back, then put the misplaced drink upright in the vacated space. & \na \\
\textcolor{Sky}{\textbf{A3}} & Restock a shelf & Move the rice bag behind the middle-shelf gap forward, with the package facing the aisle. & \na \\
\textcolor{Sky}{\textbf{A4}} & Transport a crate & Use both arms to carry the crate from checkout A to checkout B. Release it on the counter. & \na \\
\textcolor{Sky}{\textbf{A5}} & Scan at checkout & Scan the item, dock the reader, pass the item between hands in midair and pack it into the orange carton. & \na \\
\addlinespace[1.6pt]\textcolor{DeepTeal}{\textbf{B1}} & Multi-level retrieval & Find the named drink at any shelf level or depth in the open freezer and hold it outside. & A1, A2 \\
\textcolor{DeepTeal}{\textbf{B2}} & Rotate dated stock & Inspect the dates on the rice bags and arrange the stock so that older items face the aisle. & A3 \\
\textcolor{DeepTeal}{\textbf{B3}} & Scan inventory & Carry the scanner along the aisle and read all three specified product codes without displacing the stock. & A2, A3, A4, A5 \\
\addlinespace[1.6pt]\textcolor{Plum}{\textbf{C1}} & Find a dated product & Locate and retrieve the product matching the requested brand, category and production date. & B1, B2 \\
\textcolor{Plum}{\textbf{C2}} & Closed-freezer retrieval & Pull the door open by its grip and take the named drink completely out while keeping it in hand. & B1, B3 \\
\bottomrule\end{tabularx}
\end{minipage}\par

\end{document}